\documentclass[10pt,twocolumn,letterpaper]{article}

\usepackage[pagenumbers]{cvpr} 
\usepackage{multirow}
\usepackage{colortbl} 
\usepackage{titletoc}
\usepackage{comment}

\definecolor{cvprblue}{rgb}{0.21,0.49,0.74}
\usepackage[pagebackref,breaklinks,colorlinks,allcolors=cvprblue]{hyperref}

\def\confName{CVPR}
\def\confYear{2027}

\title{Do VLMs See Space Beyond Their Own Viewpoint?}

\author{Jing Mi \quad Sara Buttau \quad Marco Fiorucci \quad Alberto Testolin \quad Lamberto Ballan\\[6pt]
University of Padova\\
}

\begin{document}
\maketitle

\begin{figure*}[htbp]
    \centering
    \includegraphics[width=1.00 \textwidth]{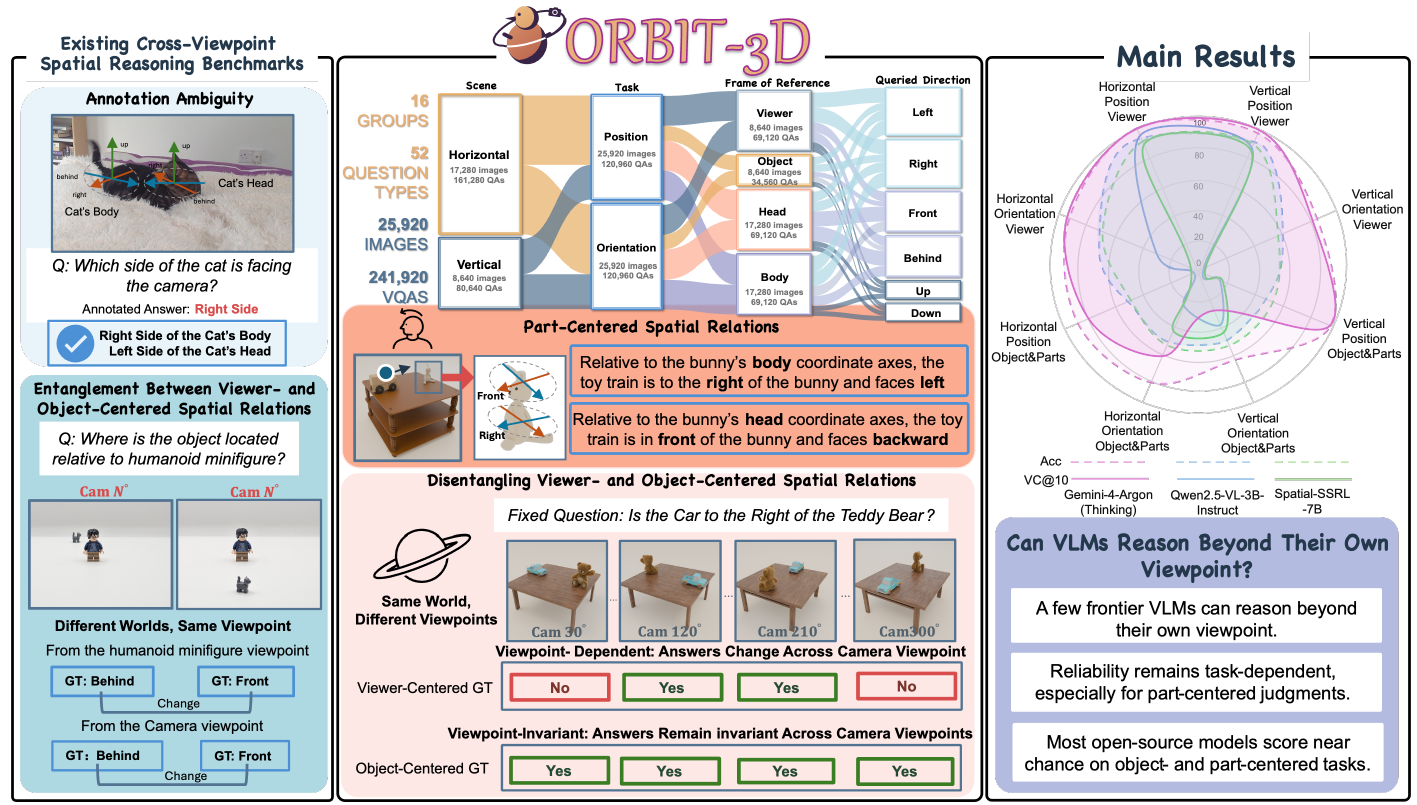}
    \caption{\textbf{Overview of ORBIT-3D Benchmark.} ORBIT-3D introduces independent head rotations and systematic camera sampling to evaluate object- and part-centered reasoning across viewpoints. In the radar charts, solid and dashed lines denote Acc and VC@10, respectively, where VC@10 is the proportion of configuration groups in which the same fixed question is answered correctly in at least 10 of the 12 viewpoints. Object\&Parts denotes the combined score over object-, head-, and body-centered questions. Scene changes affect both relations, while only viewer-centered relations vary in ORBIT-3D.}
    \label{fig:teaser}
\end{figure*}


\begin{abstract}
Spatial reasoning requires not only understanding relations between objects but also making judgments relative to a specific frame of reference. Existing benchmarks for vision-language models (VLMs) focus on whole-object relations and lack systematic evaluation of part-centered reasoning and cross-view correctness. To address this gap, we introduce ORBIT-3D, a controlled synthetic benchmark designed to diagnose failures in spatial judgments anchored to the viewer, objects, and their parts (i.e., heads and bodies), across position and orientation tasks in horizontal and vertical scenes. By rotating the head independently of the body and varying camera viewpoints, ORBIT-3D isolates viewpoint-dependent from viewpoint-invariant relations. Extensive evaluations of open-source, proprietary, and spatially fine-tuned models show that a few frontier models can reason beyond their own viewpoint, yet their performance remains uneven across tasks and less reliable across viewpoints. Most other models remain at chance level on spatial reasoning about objects and their parts, and exhibit distinct failure modes. The best-performing model reaches human-level object-centered accuracy, but trails humans on part-centered relations, especially across views. Finally, probing experiments show that poorly handled positional relations remain largely decodable from hidden states.
\end{abstract}

\section{Introduction}
\label{sec:intro}
Spatial reasoning underpins almost every setting in which vision-language models (VLMs)~\citep{li2025survey} act in or reason about the physical world~\citep{kamath2023s}, from robotics and visual navigation~\citep{jang2026context,ziliotto2025tango,zhou2026roborefer} to assistive and interactive applications~\citep{huang2024rekep,scofano2025following}. 
Spatial relations depend on the frame of reference in which they are judged: whether an object is located to the ``left'' or ``in front" depends on whether the judgment is made from the viewer’s perspective or with respect to the orientation of a reference object or one of its parts~\citep{levinson2003space, shusterman2016frames,flavell1981young}. For example, when the head rotates independently of the body, the directions defined by the head and the body diverge. Spatial reasoning beyond one’s own viewpoint therefore also requires the ability to anchor judgments to individual parts of an object, rather than only to the object as a whole~\citep{marr1978representation,ho1995interaction}.

Existing benchmarks~\citep{wang2025spatial457,tong2024cambrian,zhang2025sphere} have extensively evaluated the spatial reasoning capabilities of VLMs~\citep{cheng2024spatialrgpt,johnson2017clevr}, and increasing attention has been paid to whether models can answer questions from the perspective of objects or agents other than the viewer. However, three limitations remain, as illustrated in \cref{fig:teaser}. First, part-centered spatial relations remain unexplored. Second, existing benchmarks have yet to systematically vary camera poses to compare viewer-, object-, and part-centered judgments. Third, existing synthetic cross-view benchmarks consider only horizontal scenes and do not include vertical scenes (see \cref{tab:related}).

This motivates our central question: \textit{can VLMs reason about spatial relationships beyond their own viewpoint, and further anchor their judgments to individual object parts?} To answer this question, we propose ORBIT-3D, a benchmark for evaluating whether VLMs can reason about spatial relationships beyond their own viewpoint by grounding their judgments in whole objects and their parts. ORBIT-3D covers both horizontal and vertical scenes. By fixing each scene configuration and systematically sampling 12 camera viewpoints, via orbiting in horizontal scenes and rolling in vertical scenes, it tests whether viewer-centered judgments change correctly with the viewpoint while object-centered judgments remain correctly invariant. In addition, independent head rotations are used to evaluate the joint reliability of part-centered judgments. 

Our comprehensive evaluation shows that some frontier proprietary models can perform object- and part-centered reasoning, although their reliability remains limited by task type and scene configuration. Many of the remaining models instead exhibit viewer-centered, fixed Yes/No, or relation-term response biases. Notably, the best model matches humans in object-centered accuracy but not in cross-view correctness, especially on part-centered questions. Furthermore, linear and MLP probing on three open-source models reveals that spatial relations on which models perform poorly at the behavioral level may still be decodable from their hidden states.

Our main contributions are summarized as follows:
\begin{itemize}
    \item we introduce ORBIT-3D, a benchmark that evaluates viewer-, object-, head-, and body-centered position and orientation judgments under a unified setting, with a particular focus on part-centered spatial reasoning under independent head rotations;
    \item we design a controlled camera viewpoint sampling scheme that separately tests whether models correctly update viewer-centered judgments in response to viewpoint changes and whether they preserve correct object- and part-centered judgments;
    \item we comprehensively evaluate open-source, proprietary, and spatial reasoning-specialized models, revealing how their capabilities vary across scenes, tasks, and spatial relations, as well as the systematic response biases underlying their near-chance performance;
    \item we conduct probing analyses on 26 relation targets across three open-source models, revealing a gap between behavioral performance and decodability of spatial information, as well as how this gap varies across data splits.
\end{itemize}

\section{Related Work}
\label{sec:related}

\subsection{Spatial Reasoning Benchmarks}
Recent studies~\citep{xiao2026spatialtree,wu2026spatialscore,xie2026spatialqa} have proposed a range of benchmarks that assess spatial reasoning from different perspectives~\citep{wang2026infinibench,wang2026spatialvid,yu2026thinking}. Comprehensive benchmarks~\citep{ma20253dsrbench,jia2025omnispatial} include cross-view spatial reasoning as part of their evaluation, while ViewSpatial-Bench~\citep{li2025viewspatial} specifically examines whether models can judge spatial relations from different perspectives. However, real-world scenes entangle viewpoint, occlusion, and layout, obscuring the sources of model errors. To address this, prior work has used controlled synthetic scenes that vary specific visual factors to diagnose model capabilities~\citep{zhang2024comfort,zhang2025spinbench,goral2026beyond}. As shown in \cref{tab:related}, these benchmarks primarily focus on the viewer and whole objects, leaving head- and body-centered relations unexplored. SCOPE~\citep{kim2026diagnosing} measures prediction agreement after mapping predictions to a common frame of reference, but agreement alone does not guarantee correctness. We assess cross-view correctness by checking whether the model answers the same question correctly in at least $k$ views. Moreover, unlike multi-view benchmarks~\citep{ke2026view2space,guo2026beyond,jeong2026learning,yang2025thinking} that provide multiple views simultaneously to assess cross-view information integration~\citep{xu2026citycube,yin2025mindcube,xue2025reasoning,yeh2026seeing}, we evaluate each view independently and match responses across viewpoints only at the evaluation stage. Together with independent head rotations under fixed scene configurations, this per-view evaluation allows us to test whether models can update viewer- and head-centered judgments as the viewpoint and head pose change, while preserving object- and body-centered ones.
\subsection{Spatial Reasoning in VLMs}
To enhance the spatial reasoning capabilities of general-purpose VLMs, SpatialVLM~\citep{chen2024spatialvlm} and subsequent methods~\citep{ma2026spatialreasoner,ma2025spatialllm} perform dedicated training through spatial question-answering data and instruction tuning~\citep{liu2026spatial,cai2026scaling}. Another line of work incorporates explicit geometric information~\citep{cheng2024spatialrgpt,cai2025spatialbot,liu2026direction,zhou2026roborefer}, such as depth, point clouds, or scene graphs~\citep{huang2026ord,fan2026vlm}. Meanwhile, several approaches, either training-free or based on targeted fine-tuning, aim to improve how VLMs reason from a specified perspective~\citep{jang2026keep,chen2026geometrically,lee2025perspective} or integrate information from multiple views~\citep{zhong2026eliciting,xu2026multi}. However, these methods mainly target perspectives defined by the viewer or whole objects, and whether such improvements extend to part-centered judgments and cross-view correctness remains to be examined. We characterize the capability limits of VLMs through unified behavioral and probing analyses.

\newcommand{\cmark}{{\boldmath$\checkmark$}}
\newcommand{\xmark}{{\boldmath$\times$}}
\newcommand{\pmark}{{\boldmath$\sim$}}
\begin{table}[t]
\centering
\footnotesize
\setlength{\tabcolsep}{1.5pt}
\renewcommand{\arraystretch}{0.95}
\resizebox{\columnwidth}{!}{%
\begin{tabular}{lcc cc cccc}
\toprule

\multirow{3}{*}{\textbf{Benchmark}}
& \multirow{3}{*}{\textbf{Data Source}}
& \multirow{3}{*}{\textbf{Images / QAs}}
& \multicolumn{2}{c}{\textbf{Scene}}
& \multicolumn{4}{c}{\textbf{Spatial Relations}} \\

\cmidrule(lr){4-5}
\cmidrule(lr){6-9}

& &
& \multirow{2}{*}{\textbf{Horiz.}}
& \multirow{2}{*}{\textbf{Vert.}}
& \multirow{2}{*}{\textbf{Viewer}}
& \multirow{2}{*}{\textbf{Object}}
& \multicolumn{2}{c}{\textbf{Part}} \\

\cmidrule(lr){8-9}
& & & & & & & \textbf{Head} & \textbf{Body} \\
\midrule

3DSRBench-Real~\citep{ma20253dsrbench}
& Real
& 1.8k / 2.8k
& \cmark & \cmark
& \cmark & \cmark & \xmark & \xmark \\

OmniSpatial-Test~\citep{jia2025omnispatial}
& Real
& 1.4k / 1.5k
& \cmark & \cmark
& \cmark & \cmark & \xmark & \xmark \\

ViewSpatial-Bench~\citep{li2025viewspatial}
& Real
& 1.3k / 5.7k
& \cmark & \cmark
& \cmark & \cmark & \xmark & \xmark \\

SpinBench~\citep{zhang2025spinbench}
& Synthetic
& 2.7k / 2.7k
& \cmark & \xmark
& \cmark & \cmark & \xmark & \xmark \\

COMFORT-Car~\citep{zhang2024comfort}
& Synthetic
& 3.0k / 11.8k
& \cmark & \xmark
& \cmark & \cmark & \xmark & \xmark \\

Isle-Bric-V2~\citep{goral2026beyond}
& Synthetic
& 0.1k / 1.0k
& \cmark & \xmark
& \cmark & \cmark & \xmark & \xmark \\

SCOPE~\citep{kim2026diagnosing}
& Mixed
& 7.5k / 20.1k
& \cmark & \xmark
& \cmark & \cmark & \xmark & \xmark \\
\midrule

\rowcolor{gray!15}
\textbf{ORBIT-3D (Ours)}
& \textbf{Synthetic}
& \textbf{25.9k / 241.9k}
& \cmark & \cmark
& \cmark & \cmark & \cmark & \cmark \\

\bottomrule
\end{tabular}%
}
\caption{
\textbf{Comparison with related spatial reasoning benchmarks.}
To the best of our knowledge, ORBIT-3D is the first benchmark to evaluate
head- and body-centered spatial reasoning in VLMs through systematic
camera-pose sampling.
}
\label{tab:related}
\end{table}

\section{The ORBIT-3D Benchmark}
\label{sec:benchmark}

We introduce ORBIT-3D, a new evaluation protocol comprising a dataset, a suite of question types, and new metrics, designed to assess whether VLMs can reason about spatial relationships beyond their own viewpoint by grounding their judgments in whole objects and their parts.

\subsection{Scene Setup}
ORBIT-3D uses Blender to construct controlled synthetic scenes. Each scene contains a \textit{reference object}, a \textit{target object}, and a \textit{supporting object}. We use three reference objects with clearly identifiable head and body orientations: Teddy Bear, Bunny Soft Toy, and Pinocchio. The target objects span ten categories: Cat, Car, Piggy Bank, Toy Train, Airplane, Elephant, Robot, Penguin, Dog, and Toy Duck. The supporting objects include two categories: Table and Shelf. We construct two types of scenes: horizontal and vertical. In horizontal scenes, the target object is placed in front of, behind, to the left of, or to the right of the reference object, whereas in vertical scenes, it is placed above or below the reference object; in both cases, the target object is rendered with varying orientations. The reference object is rendered in three poses: \textit{canonical}, \textit{head turned left}, and \textit{head turned right}. For each of the 2,160 fixed configurations, we sample 12 camera viewpoints, yielding a total of 25,920 images and 241,920 question--answer pairs.

\subsection{Task Formulation}
\begin{figure}[t]
    \centering
    \includegraphics[width=0.99 \columnwidth]{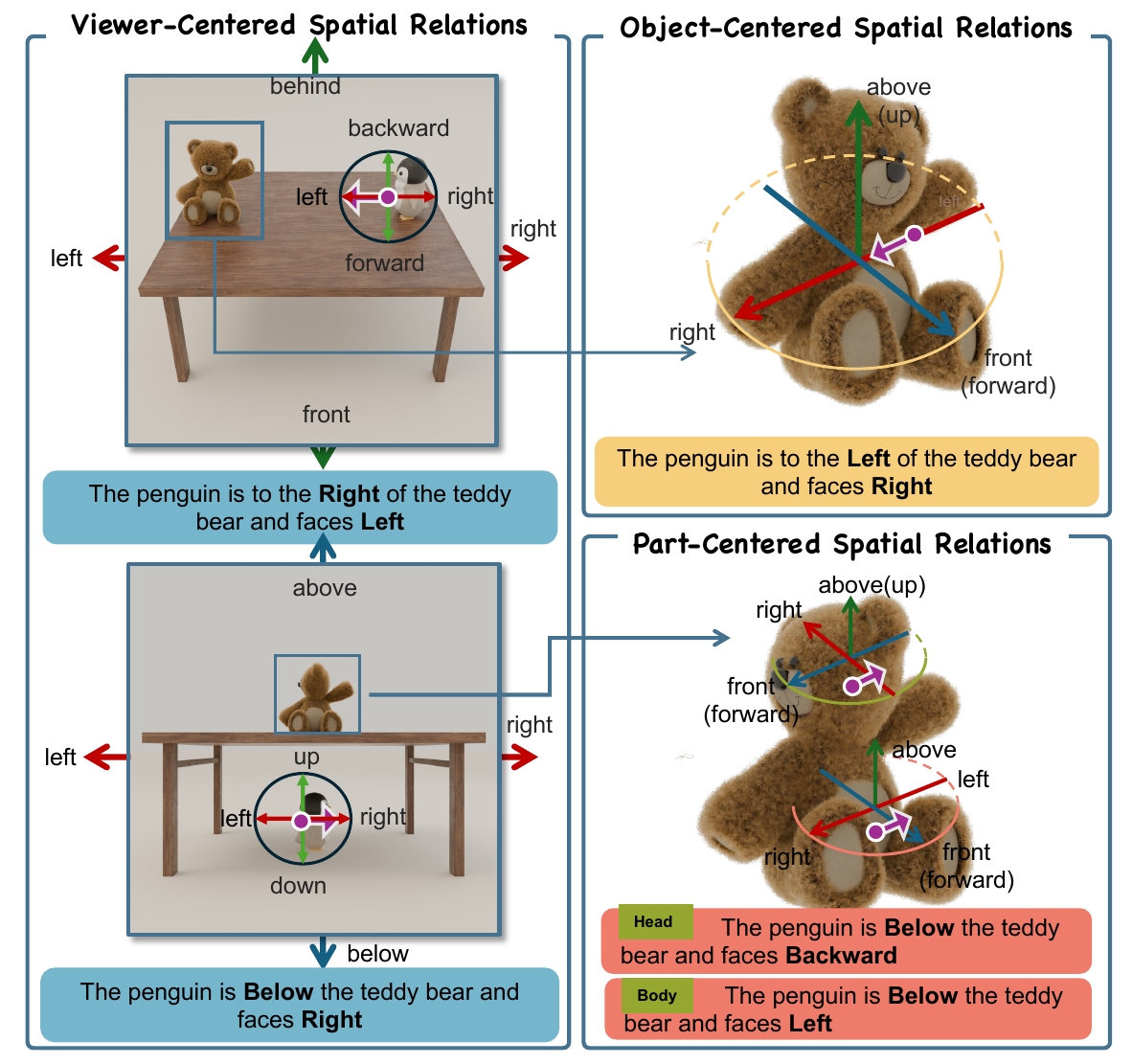}
    \caption{\textbf{Direction definitions for position and orientation tasks.} Position tasks determine where the target object is located, whereas orientation tasks determine where its frontal direction points.}
    \label{fig:Frames of Reference}
\end{figure}

\begin{figure*}
    \centering
    \includegraphics[width=0.97 \textwidth]{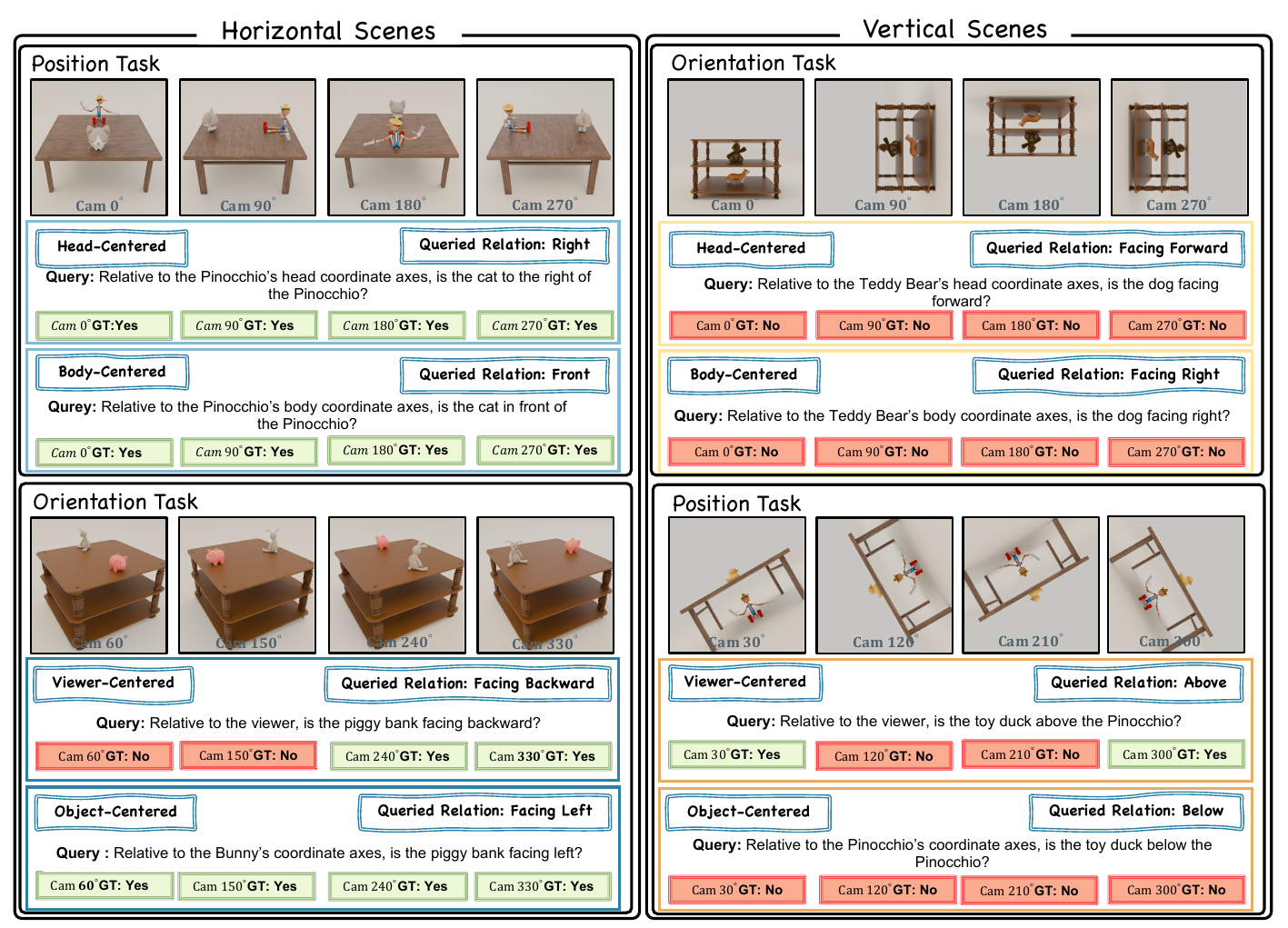}
    \caption{\textbf{Task examples in ORBIT-3D.} The scene and question are fixed while only the camera viewpoint varies: the ground-truth answers to viewer-centered questions change with the viewpoint, whereas those to object- and part-centered questions remain unchanged. For clarity, we show a subset of views sampled at $90^\circ$ intervals, together with their ground-truth answers.}
    \label{fig:test cases}
\end{figure*}

Following prior work~\citep{li2025viewspatial,ma20253dsrbench,wang2025spatial457}, we divide spatial relation judgments into two task types: \textit{position and orientation}. Position tasks require determining whether the target object is located in a given direction within the specified frame of reference, whereas orientation tasks require determining whether the frontal direction of the target object points in a given direction within that frame. The two task types thus concern \emph{where} the target object is located and \emph{where} it is facing, respectively, and both are formulated as Yes/No questions.  \Cref{fig:Frames of Reference} illustrates the spatial relations of the two task types and their corresponding direction definitions. We consider six canonical directions, namely left, right, front, behind, up, and down. For viewer-centered left/right and front/behind relations, we follow the directional interpretation convention of English speakers adopted in~\citep{zhang2024comfort}. Position questions use the phrases \textit{to the left of}, \textit{to the right of}, \textit{in front of}, \textit{behind}, \textit{above}, and \textit{below}, while orientation questions use \textit{facing left}, \textit{facing right}, \textit{facing forward}, \textit{facing backward}, \textit{facing up}, and \textit{facing down}. To make the basis of each spatial judgment explicit, we specify the frame of reference in each question as the viewer, the whole reference object, or its body or head. Viewer-centered questions are phrased as ``Relative to the viewer, \ldots'', whereas object- and part-centered questions are phrased as ``Relative to [the reference object/part]'s coordinate axes, \ldots''. To balance ``Yes'' and ``No'' answers, we query both directions of each opposite pair. \Cref{fig:test cases} shows representative examples of position and orientation tasks in both horizontal and vertical scenes. Complete prompts and data statistics are provided in the supplementary material.

\subsection{Spatial Relations Anchored to the Viewer, Objects, and Parts}

In the canonical pose, the head and body of the reference object face the same direction, so this pose alone cannot reveal whether a model grounds its judgments in the whole object or in a specific part. To address this, ORBIT-3D includes poses in which the head is independently rotated by $90^\circ$ to the left or right. This rotation decouples the horizontal directions defined by the head from those defined by the body, while keeping the body and all other scene attributes unchanged. Given that head rotation leaves the up/down directions unchanged, vertical position relations cannot distinguish head- from body-defined directions; instead, they serve as a control for whether models preserve correct judgments of unaffected relations after head rotation. The canonical pose is used to evaluate viewer- and object-centered relations, whereas the head-rotated poses are used to evaluate head- and body-centered relations. Under matched conditions, each body-centered question shares the same ground-truth answer as its corresponding object-centered question in the canonical pose, whereas the ground truth of each head-centered question is determined by the rotated head orientation. This design allows us to examine whether models can correctly update head-centered relations while maintaining correct body-centered judgments.

\subsection{Camera-Pose Sampling}

For each fixed scene configuration, we adopt one of two camera sampling schemes, as illustrated in \cref{fig:test cases}. In horizontal scenes, the camera orbits around the center of the supporting object within the horizontal plane. This tests whether models can update viewer-centered judgments as the observation position changes, while preserving correct object- and part-centered judgments. In vertical scenes, horizontal orbiting does not change the up/down relations from the viewer's perspective. We therefore fix the camera position and only roll the camera about its optical axis. Although sideways or upside-down views are less natural, this design decouples object-centered from viewer-centered up/down relations while preserving scene geometry, depth, and occlusion. Such views also reflect practical scenarios, such as tilted cameras on mobile devices. Both schemes generate 12 viewpoints at $30^\circ$ intervals, with the object configuration held fixed throughout. The two sampling schemes vary the observation position and the image-plane orientation, respectively, providing complementary conditions for evaluating models' spatial judgments. Object- and part-centered questions always have a unique answer, whereas 11,520 viewer-centered questions fall on geometric boundaries, i.e., the target object's position or frontal direction lies on the plane separating the queried direction from its opposite.
\subsection{Metrics}
\label{metrics}
In this section, we present the evaluation metrics adopted in our experiments, which quantify individual-answer accuracy, cross-view correctness, joint correctness across head poses and the decodability of spatial relations from hidden states.

\noindent\textbf{Answer accuracy (Acc).}
Let $\hat{y}_q$ denote the model's final response to question $q$,
and let $\mathcal{A}_q$ be the set of acceptable answers.
We define accuracy over $N$ questions as
\begin{equation}
\mathrm{Acc}
= \frac{1}{N}\sum_{q=1}^{N}
\mathbb{I}\!\left[\hat{y}_q \in \mathcal{A}_q\right].
\end{equation}
Non-boundary questions accept only the correct Yes/No answer,
while geometric boundary questions accept both Yes and No.
We denote the correctness of question $q$ by
$c(q) = \mathbb{I}\!\left[\hat{y}_q \in \mathcal{A}_q\right] \in \{0,1\}$.

\noindent\textbf{Cross-view correctness (VC@$k$).}
Let $\mathcal{G}$ denote the set of evaluation groups, where each group $g$
fixes a scene configuration and a question across $V$ sampled camera
viewpoints, and let $q_{g,v}$ denote the question instance at viewpoint $v$.
For $1 \leq k \leq V$, VC@$k$ is the proportion of groups in which the model
answers correctly in at least $k$ viewpoints:
\begin{equation}
\mathrm{VC@}k =
\frac{1}{|\mathcal{G}|}
\sum_{g\in\mathcal{G}}
\mathbb{I}\!\left[
\sum_{v=1}^{V} c(q_{g,v}) \geq k
\right].
\end{equation}
Each response is scored against the ground truth for its viewpoint.

\noindent\textbf{Conditional part-pose reliability.}
We test whether a model that resolves the whole-object spatial relations can also
separate the head and body frames once they are misaligned. Each group $g$
contains three images with the same scene and camera but different head
poses: canonical, turned left ($L$), and turned right ($R$). We keep the
eligible groups $\mathcal{E}$ in which both whole-object questions on the
canonical image are answered correctly. Let $H_g$ ($B_g$) be $1$ if all
four head-centered (body-centered) questions, two per rotated pose, are
correct and $0$ otherwise. We define head-pose and body-pose accuracy as:
\begin{equation}
\mathrm{HPA}=\frac{1}{|\mathcal{E}|}\sum_{g\in\mathcal{E}}H_g,\qquad
\mathrm{BPA}=\frac{1}{|\mathcal{E}|}\sum_{g\in\mathcal{E}}B_g\quad.
\end{equation}
Conditional part-pose joint accuracy (CPJA) requires all eight questions to be correct:
\begin{equation}
\mathrm{CPJA}
=
\frac{1}{|\mathcal{E}|}
\sum_{g\in\mathcal{E}}
H_g B_g.
\end{equation}
These metrics share the same eligible groups within each model and evaluation subset. The metrics are undefined when $|\mathcal{E}|=0$.

\noindent\textbf{Probe evaluation.}
We measure the decodability of spatial relations using balanced accuracy (BA), defined as mean recall across $C$ classes: \begin{equation}
\mathrm{BA}
=
\frac{1}{C}\sum_{j=1}^{C}
\frac{\mathrm{TP}_j}{\mathrm{TP}_j+\mathrm{FN}_j},
\end{equation}
where $\mathrm{TP}_j$ and $\mathrm{FN}_j$ denote the numbers of true positives and false negatives for class $j$, respectively. Viewer-centered questions on geometric boundaries are excluded from probe evaluation, as their spatial relation labels are ambiguous.

\section{Experiments}
\label{sec:experiments}

\definecolor{hmain}{RGB}{198,220,242}
\definecolor{hsub}{RGB}{225,238,250}
\definecolor{hbody}{RGB}{247,250,253}
\definecolor{hbestbg}{RGB}{126,174,219}
\definecolor{hsecondbg}{RGB}{195,219,241}
\definecolor{vmain}{RGB}{246,211,176}
\definecolor{vsub}{RGB}{252,233,213}
\definecolor{vbody}{RGB}{254,249,243}
\definecolor{vbestbg}{RGB}{232,162,92}
\definecolor{vsecondbg}{RGB}{248,211,174}
\definecolor{groupgray}{RGB}{238,238,238}
\newcommand{\rankbox}[2]{\begingroup\setlength{\fboxsep}{0.7pt}\colorbox{#1}{\strut#2}\endgroup}
\newcommand{\hbest}[1]{\rankbox{hbestbg}{\textbf{#1}}}
\newcommand{\hsecond}[1]{\rankbox{hsecondbg}{\underline{#1}}}
\newcommand{\vbest}[1]{\rankbox{vbestbg}{\textbf{#1}}}
\newcommand{\vsecond}[1]{\rankbox{vsecondbg}{\underline{#1}}}

\begin{table*}[t]
\centering
\scriptsize
\setlength{\tabcolsep}{1.2pt}
\renewcommand{\arraystretch}{0.92}
\resizebox{\textwidth}{!}{%
\begin{tabular}{lcc*{4}{c}*{4}{c}*{4}{c}*{4}{c}}
\toprule
\multirow{3}{*}[-5pt]{Model} & \multirow{3}{*}[-5pt]{Rank} & \multirow{3}{*}[-5pt]{\shortstack{Overall\\[-1pt]
{Acc/VC@10}}} & \multicolumn{8}{c}{\cellcolor{hmain}\textbf{Horizontal Scene}} & \multicolumn{8}{c}{\cellcolor{vmain}\textbf{Vertical Scene}} \\
\cmidrule(lr){4-11}\cmidrule(lr){12-19}
& & & \multicolumn{4}{c}{\cellcolor{hsub}\textbf{Position}} & \multicolumn{4}{c}{\cellcolor{hsub}\textbf{Orientation}} & \multicolumn{4}{c}{\cellcolor{vsub}\textbf{Position}} & \multicolumn{4}{c}{\cellcolor{vsub}\textbf{Orientation}} \\
\cmidrule(lr){4-7}\cmidrule(lr){8-11}\cmidrule(lr){12-15}\cmidrule(lr){16-19}
& & & \cellcolor{hsub}Viewer & \cellcolor{hsub}Object & \cellcolor{hsub}Body & \cellcolor{hsub}Head & \cellcolor{hsub}Viewer & \cellcolor{hsub}Object & \cellcolor{hsub}Body & \cellcolor{hsub}Head & \cellcolor{vsub}Viewer & \cellcolor{vsub}Object & \cellcolor{vsub}Body & \cellcolor{vsub}Head & \cellcolor{vsub}Viewer & \cellcolor{vsub}Object & \cellcolor{vsub}Body & \cellcolor{vsub}Head \\
\midrule
\textbf{Random Baseline} & -- & 52.4/2.9 & \cellcolor{hbody}58.3/5.5 & \cellcolor{hbody}50.0/1.9 & \cellcolor{hbody}50.0/1.9 & \cellcolor{hbody}50.0/1.9 & \cellcolor{hbody}58.3/5.5 & \cellcolor{hbody}50.0/1.9 & \cellcolor{hbody}50.0/1.9 & \cellcolor{hbody}50.0/1.9 & \cellcolor{vbody}58.3/5.5 & \cellcolor{vbody}50.0/1.9 & \cellcolor{vbody}50.0/1.9 & \cellcolor{vbody}50.0/1.9 & \cellcolor{vbody}58.3/5.5 & \cellcolor{vbody}50.0/1.9 & \cellcolor{vbody}50.0/1.9 & \cellcolor{vbody}50.0/1.9 \\
\textbf{Blind Baseline} & -- & 52.4/35.7 & \cellcolor{hbody}58.3/0.0 & \cellcolor{hbody}50.0/50.0 & \cellcolor{hbody}50.0/50.0 & \cellcolor{hbody}50.0/50.0 & \cellcolor{hbody}58.3/0.0 & \cellcolor{hbody}50.0/50.0 & \cellcolor{hbody}50.0/50.0 & \cellcolor{hbody}50.0/50.0 & \cellcolor{vbody}58.3/0.0 & \cellcolor{vbody}50.0/50.0 & \cellcolor{vbody}50.0/50.0 & \cellcolor{vbody}50.0/50.0 & \cellcolor{vbody}58.3/0.0 & \cellcolor{vbody}50.0/50.0 & \cellcolor{vbody}50.0/50.0 & \cellcolor{vbody}50.0/50.0 \\
\midrule
\rowcolor{groupgray}
\multicolumn{19}{c}{\textbf{Proprietary Models}} \\
\midrule
Claude-Sonnet-5.5-2026-09-28 (Thinking) & 3 & 69.8/41.6 & \cellcolor{hbody}\hsecond{99.9}/\hbest{100.0} & \cellcolor{hbody}67.8/28.1 & \cellcolor{hbody}61.1/18.8 & \cellcolor{hbody}60.6/13.1 & \cellcolor{hbody}82.1/62.2 & \cellcolor{hbody}60.0/18.9 & \cellcolor{hbody}54.8/16.6 & \cellcolor{hbody}56.8/18.7 & \cellcolor{vbody}\vsecond{99.7}/\vsecond{99.9} & \cellcolor{vbody}\vsecond{95.2}/\vsecond{94.0} & \cellcolor{vbody}89.5/78.8 & \cellcolor{vbody}89.1/79.3 & \cellcolor{vbody}73.2/36.7 & \cellcolor{vbody}41.6/0.6 & \cellcolor{vbody}35.5/1.5 & \cellcolor{vbody}53.1/24.2 \\
Claude-Sonnet-5-2026-06-30 (Thinking) & 16 & 58.3/23.7 & \cellcolor{hbody}92.9/92.2 & \cellcolor{hbody}49.9/4.7 & \cellcolor{hbody}50.4/9.2 & \cellcolor{hbody}50.0/7.1 & \cellcolor{hbody}61.2/7.6 & \cellcolor{hbody}50.5/22.0 & \cellcolor{hbody}50.0/22.2 & \cellcolor{hbody}49.8/20.1 & \cellcolor{vbody}91.3/88.0 & \cellcolor{vbody}55.7/6.7 & \cellcolor{vbody}56.3/6.6 & \cellcolor{vbody}56.4/7.9 & \cellcolor{vbody}58.4/0.9 & \cellcolor{vbody}49.7/7.1 & \cellcolor{vbody}49.6/10.7 & \cellcolor{vbody}49.9/32.8 \\
Claude-Sonnet-5-2026-06-30 & 17 & 58.2/33.1 & \cellcolor{hbody}92.4/91.1 & \cellcolor{hbody}50.8/5.7 & \cellcolor{hbody}50.8/9.3 & \cellcolor{hbody}50.6/11.6 & \cellcolor{hbody}60.1/3.8 & \cellcolor{hbody}50.2/41.4 & \cellcolor{hbody}50.1/44.1 & \cellcolor{hbody}50.0/41.1 & \cellcolor{vbody}89.2/83.5 & \cellcolor{vbody}55.6/16.0 & \cellcolor{vbody}55.9/17.4 & \cellcolor{vbody}56.5/20.9 & \cellcolor{vbody}58.5/0.2 & \cellcolor{vbody}50.4/44.4 & \cellcolor{vbody}50.1/46.6 & \cellcolor{vbody}50.5/47.2 \\
Gemini-4-Argon-2026-09-30 (Thinking) & 1 & \hbest{87.0}/\hbest{75.6} & \cellcolor{hbody}\hbest{100.0}/\hbest{100.0} & \cellcolor{hbody}\hbest{97.9}/\hbest{99.6} & \cellcolor{hbody}\hbest{90.5}/\hbest{86.6} & \cellcolor{hbody}\hbest{83.1}/\hbest{63.3} & \cellcolor{hbody}\hbest{91.3}/\hbest{92.0} & \cellcolor{hbody}\hbest{89.3}/\hbest{81.6} & \cellcolor{hbody}\hbest{80.5}/\hbest{59.0} & \cellcolor{hbody}\hbest{77.5}/\hbest{52.0} & \cellcolor{vbody}98.6/\vbest{100.0} & \cellcolor{vbody}\vbest{100.0}/\vbest{100.0} & \cellcolor{vbody}\vbest{99.8}/\vbest{99.7} & \cellcolor{vbody}\vbest{99.6}/\vbest{100.0} & \cellcolor{vbody}\vbest{86.6}/\vbest{81.1} & \cellcolor{vbody}\vsecond{57.7}/6.0 & \cellcolor{vbody}\vsecond{51.6}/5.9 & \cellcolor{vbody}\vbest{79.7}/\vbest{60.9} \\
Gemini-3.8-Flash-2026-09-02 (Thinking) & 2 & \hsecond{78.4}/\hsecond{62.5} & \cellcolor{hbody}99.7/\hbest{100.0} & \cellcolor{hbody}\hsecond{86.0}/\hsecond{69.5} & \cellcolor{hbody}\hsecond{70.8}/41.4 & \cellcolor{hbody}\hsecond{78.1}/\hsecond{53.3} & \cellcolor{hbody}\hsecond{84.2}/\hsecond{67.5} & \cellcolor{hbody}\hsecond{73.4}/\hsecond{52.7} & \cellcolor{hbody}\hsecond{60.7}/44.5 & \cellcolor{hbody}\hsecond{68.5}/\hsecond{50.3} & \cellcolor{vbody}\vbest{99.8}/\vbest{100.0} & \cellcolor{vbody}92.5/86.2 & \cellcolor{vbody}\vsecond{91.8}/\vsecond{85.0} & \cellcolor{vbody}\vsecond{91.7}/\vsecond{87.6} & \cellcolor{vbody}\vsecond{80.8}/\vsecond{57.7} & \cellcolor{vbody}\vbest{62.4}/38.5 & \cellcolor{vbody}\vbest{55.1}/37.4 & \cellcolor{vbody}\vsecond{66.4}/47.4 \\
Gemini-2.5-Flash-2025-06-17 & 20 & 57.2/30.6 & \cellcolor{hbody}83.4/60.9 & \cellcolor{hbody}50.7/16.2 & \cellcolor{hbody}50.4/17.9 & \cellcolor{hbody}50.0/14.3 & \cellcolor{hbody}63.6/17.9 & \cellcolor{hbody}49.6/40.5 & \cellcolor{hbody}49.8/44.3 & \cellcolor{hbody}49.7/36.6 & \cellcolor{vbody}82.3/63.9 & \cellcolor{vbody}57.5/22.1 & \cellcolor{vbody}56.6/19.9 & \cellcolor{vbody}56.3/15.3 & \cellcolor{vbody}58.8/5.5 & \cellcolor{vbody}50.0/36.0 & \cellcolor{vbody}49.3/36.5 & \cellcolor{vbody}49.5/32.9 \\
GPT-5.6-Luna-2026-07-09 & 21 & 56.8/25.7 & \cellcolor{hbody}82.9/59.7 & \cellcolor{hbody}49.7/15.9 & \cellcolor{hbody}50.5/27.6 & \cellcolor{hbody}50.5/28.8 & \cellcolor{hbody}66.7/21.9 & \cellcolor{hbody}50.0/20.5 & \cellcolor{hbody}49.7/18.1 & \cellcolor{hbody}50.2/20.7 & \cellcolor{vbody}70.9/25.8 & \cellcolor{vbody}55.7/24.0 & \cellcolor{vbody}54.1/26.6 & \cellcolor{vbody}53.6/34.3 & \cellcolor{vbody}60.8/8.5 & \cellcolor{vbody}49.7/10.2 & \cellcolor{vbody}49.9/8.3 & \cellcolor{vbody}50.4/29.7 \\
\midrule
\rowcolor{groupgray}
\multicolumn{19}{c}{\textbf{Open-Source Models}} \\
\midrule
Qwen2.5-VL-3B-Instruct & 13 & 58.6/29.6 & \cellcolor{hbody}96.6/97.1 & \cellcolor{hbody}49.9/0.0 & \cellcolor{hbody}49.9/0.2 & \cellcolor{hbody}50.4/0.7 & \cellcolor{hbody}64.3/33.3 & \cellcolor{hbody}49.6/24.9 & \cellcolor{hbody}49.7/24.0 & \cellcolor{hbody}49.8/24.6 & \cellcolor{vbody}94.9/92.7 & \cellcolor{vbody}50.6/11.5 & \cellcolor{vbody}52.1/17.6 & \cellcolor{vbody}53.0/20.9 & \cellcolor{vbody}60.4/4.9 & \cellcolor{vbody}49.7/31.0 & \cellcolor{vbody}49.7/31.5 & \cellcolor{vbody}49.9/49.1 \\
Qwen2.5-VL-7B-Instruct & 12 & 58.8/32.6 & \cellcolor{hbody}96.0/95.4 & \cellcolor{hbody}50.2/0.5 & \cellcolor{hbody}50.1/0.6 & \cellcolor{hbody}50.1/0.7 & \cellcolor{hbody}63.9/13.1 & \cellcolor{hbody}50.3/45.5 & \cellcolor{hbody}50.1/45.9 & \cellcolor{hbody}50.2/47.1 & \cellcolor{vbody}91.7/86.0 & \cellcolor{vbody}54.7/7.1 & \cellcolor{vbody}55.3/10.9 & \cellcolor{vbody}55.5/10.8 & \cellcolor{vbody}59.9/4.7 & \cellcolor{vbody}49.1/43.3 & \cellcolor{vbody}49.5/45.9 & \cellcolor{vbody}50.0/\vsecond{50.0} \\
Qwen2.5-VL-32B-Instruct & 6 & 59.5/24.6 & \cellcolor{hbody}96.0/97.7 & \cellcolor{hbody}50.5/3.4 & \cellcolor{hbody}50.2/1.1 & \cellcolor{hbody}50.6/1.3 & \cellcolor{hbody}69.0/34.0 & \cellcolor{hbody}50.6/15.8 & \cellcolor{hbody}50.3/16.4 & \cellcolor{hbody}50.1/14.9 & \cellcolor{vbody}96.4/95.8 & \cellcolor{vbody}53.8/3.8 & \cellcolor{vbody}53.7/5.8 & \cellcolor{vbody}54.6/3.2 & \cellcolor{vbody}61.6/9.6 & \cellcolor{vbody}48.4/11.2 & \cellcolor{vbody}48.8/12.5 & \cellcolor{vbody}50.2/32.7 \\
Qwen2.5-VL-72B-Instruct & 4 & 59.6/33.1 & \cellcolor{hbody}95.9/99.4 & \cellcolor{hbody}49.2/1.1 & \cellcolor{hbody}49.1/3.1 & \cellcolor{hbody}50.2/1.8 & \cellcolor{hbody}71.7/37.8 & \cellcolor{hbody}49.9/36.0 & \cellcolor{hbody}50.0/36.2 & \cellcolor{hbody}49.9/34.9 & \cellcolor{vbody}97.5/97.5 & \cellcolor{vbody}53.0/4.6 & \cellcolor{vbody}54.4/12.7 & \cellcolor{vbody}54.3/10.3 & \cellcolor{vbody}65.3/15.2 & \cellcolor{vbody}46.5/28.1 & \cellcolor{vbody}46.9/30.1 & \cellcolor{vbody}50.1/49.5 \\
Qwen3-VL-4B-Instruct & 7 & 59.4/31.7 & \cellcolor{hbody}96.8/98.5 & \cellcolor{hbody}50.1/1.9 & \cellcolor{hbody}50.5/3.7 & \cellcolor{hbody}50.6/2.9 & \cellcolor{hbody}64.6/24.4 & \cellcolor{hbody}49.8/30.3 & \cellcolor{hbody}50.0/32.4 & \cellcolor{hbody}50.2/30.5 & \cellcolor{vbody}92.7/89.7 & \cellcolor{vbody}58.3/15.0 & \cellcolor{vbody}57.9/17.8 & \cellcolor{vbody}58.4/19.2 & \cellcolor{vbody}59.8/2.4 & \cellcolor{vbody}49.0/42.5 & \cellcolor{vbody}49.0/42.9 & \cellcolor{vbody}49.9/48.9 \\
Qwen3-VL-8B-Instruct & 8 & 59.4/30.1 & \cellcolor{hbody}97.4/98.9 & \cellcolor{hbody}49.4/1.8 & \cellcolor{hbody}49.2/4.5 & \cellcolor{hbody}50.2/2.6 & \cellcolor{hbody}70.1/33.3 & \cellcolor{hbody}50.1/25.2 & \cellcolor{hbody}50.0/27.0 & \cellcolor{hbody}49.9/26.6 & \cellcolor{vbody}88.0/85.1 & \cellcolor{vbody}56.7/14.2 & \cellcolor{vbody}56.8/22.3 & \cellcolor{vbody}56.8/14.2 & \cellcolor{vbody}61.8/10.6 & \cellcolor{vbody}47.5/18.5 & \cellcolor{vbody}47.9/20.6 & \cellcolor{vbody}50.0/\vsecond{50.0} \\
Qwen3-VL-30B-A3B-Instruct & 5 & 59.6/38.3 & \cellcolor{hbody}99.1/\hsecond{99.8} & \cellcolor{hbody}49.8/6.0 & \cellcolor{hbody}50.0/10.9 & \cellcolor{hbody}50.0/16.8 & \cellcolor{hbody}66.4/18.5 & \cellcolor{hbody}50.1/47.8 & \cellcolor{hbody}50.0/47.3 & \cellcolor{hbody}50.1/47.8 & \cellcolor{vbody}96.2/95.2 & \cellcolor{vbody}55.7/23.3 & \cellcolor{vbody}56.1/19.5 & \cellcolor{vbody}54.6/16.1 & \cellcolor{vbody}60.2/2.2 & \cellcolor{vbody}49.7/\vsecond{49.6} & \cellcolor{vbody}49.7/\vsecond{49.8} & \cellcolor{vbody}50.0/49.2 \\
LLaVA-NeXT-Vicuna-7B & 24 & 55.3/40.8 & \cellcolor{hbody}79.6/53.4 & \cellcolor{hbody}50.1/35.4 & \cellcolor{hbody}50.3/38.3 & \cellcolor{hbody}49.8/40.4 & \cellcolor{hbody}58.8/8.9 & \cellcolor{hbody}50.0/48.8 & \cellcolor{hbody}50.0/48.3 & \cellcolor{hbody}50.0/48.8 & \cellcolor{vbody}75.6/42.7 & \cellcolor{vbody}50.4/50.0 & \cellcolor{vbody}50.0/50.0 & \cellcolor{vbody}50.1/50.0 & \cellcolor{vbody}58.4/3.6 & \cellcolor{vbody}50.0/\vbest{50.0} & \cellcolor{vbody}50.0/\vbest{50.0} & \cellcolor{vbody}50.0/49.6 \\
LLaVA-NeXT-Vicuna-13B & 25 & 55.3/37.4 & \cellcolor{hbody}78.7/49.0 & \cellcolor{hbody}50.1/27.3 & \cellcolor{hbody}49.9/31.0 & \cellcolor{hbody}49.6/31.0 & \cellcolor{hbody}59.0/0.8 & \cellcolor{hbody}50.0/49.7 & \cellcolor{hbody}50.0/49.8 & \cellcolor{hbody}50.0/49.1 & \cellcolor{vbody}72.9/37.3 & \cellcolor{vbody}51.9/46.2 & \cellcolor{vbody}51.7/50.0 & \cellcolor{vbody}51.6/50.0 & \cellcolor{vbody}59.0/2.0 & \cellcolor{vbody}50.0/\vbest{50.0} & \cellcolor{vbody}50.0/\vbest{50.0} & \cellcolor{vbody}50.0/49.8 \\
LLaVA-OneVision-7B & 10 & 59.0/33.0 & \cellcolor{hbody}92.4/85.4 & \cellcolor{hbody}50.0/12.5 & \cellcolor{hbody}50.3/13.1 & \cellcolor{hbody}50.2/15.5 & \cellcolor{hbody}64.8/22.3 & \cellcolor{hbody}49.3/24.9 & \cellcolor{hbody}49.5/21.7 & \cellcolor{hbody}49.9/24.2 & \cellcolor{vbody}90.9/86.0 & \cellcolor{vbody}62.9/44.4 & \cellcolor{vbody}59.9/46.7 & \cellcolor{vbody}58.9/46.6 & \cellcolor{vbody}59.3/7.4 & \cellcolor{vbody}50.1/24.6 & \cellcolor{vbody}49.7/23.9 & \cellcolor{vbody}50.0/45.6 \\
InternVL3.5-8B & 19 & 57.6/25.4 & \cellcolor{hbody}91.4/83.3 & \cellcolor{hbody}49.5/5.1 & \cellcolor{hbody}49.3/6.2 & \cellcolor{hbody}50.4/5.8 & \cellcolor{hbody}60.8/17.2 & \cellcolor{hbody}49.8/18.8 & \cellcolor{hbody}49.9/23.4 & \cellcolor{hbody}49.8/24.4 & \cellcolor{vbody}87.4/77.4 & \cellcolor{vbody}53.2/7.3 & \cellcolor{vbody}54.1/13.4 & \cellcolor{vbody}53.4/16.6 & \cellcolor{vbody}59.7/3.0 & \cellcolor{vbody}49.7/17.7 & \cellcolor{vbody}50.3/24.0 & \cellcolor{vbody}49.9/41.9 \\
InternVL3.5-14B & 15 & 58.3/29.5 & \cellcolor{hbody}91.6/87.4 & \cellcolor{hbody}50.2/6.1 & \cellcolor{hbody}50.4/6.3 & \cellcolor{hbody}50.2/5.2 & \cellcolor{hbody}62.3/21.1 & \cellcolor{hbody}49.8/25.0 & \cellcolor{hbody}50.1/31.0 & \cellcolor{hbody}49.8/27.6 & \cellcolor{vbody}86.1/77.2 & \cellcolor{vbody}57.3/18.3 & \cellcolor{vbody}58.0/18.4 & \cellcolor{vbody}58.7/22.6 & \cellcolor{vbody}59.7/4.7 & \cellcolor{vbody}49.9/39.4 & \cellcolor{vbody}50.1/40.2 & \cellcolor{vbody}50.1/38.1 \\
InternVL3.5-38B & 9 & 59.1/27.3 & \cellcolor{hbody}96.5/96.8 & \cellcolor{hbody}50.0/0.0 & \cellcolor{hbody}49.6/0.3 & \cellcolor{hbody}49.9/0.4 & \cellcolor{hbody}66.6/28.1 & \cellcolor{hbody}50.3/25.9 & \cellcolor{hbody}50.1/23.8 & \cellcolor{hbody}50.1/24.9 & \cellcolor{vbody}92.0/88.9 & \cellcolor{vbody}56.1/11.7 & \cellcolor{vbody}55.8/12.9 & \cellcolor{vbody}56.3/9.6 & \cellcolor{vbody}60.2/5.4 & \cellcolor{vbody}48.5/28.3 & \cellcolor{vbody}49.1/23.2 & \cellcolor{vbody}49.9/39.0 \\
Gemma-3-4B & 28 & 52.8/32.1 & \cellcolor{hbody}58.7/0.8 & \cellcolor{hbody}50.2/48.8 & \cellcolor{hbody}49.9/\hsecond{49.6} & \cellcolor{hbody}49.9/48.7 & \cellcolor{hbody}58.5/0.7 & \cellcolor{hbody}49.8/41.7 & \cellcolor{hbody}49.8/41.8 & \cellcolor{hbody}49.9/41.6 & \cellcolor{vbody}61.0/5.5 & \cellcolor{vbody}52.2/45.0 & \cellcolor{vbody}51.2/44.5 & \cellcolor{vbody}52.2/44.8 & \cellcolor{vbody}58.3/1.1 & \cellcolor{vbody}50.2/40.8 & \cellcolor{vbody}50.0/38.0 & \cellcolor{vbody}50.1/40.3 \\
Gemma-3-12B & 23 & 56.0/32.8 & \cellcolor{hbody}80.2/51.9 & \cellcolor{hbody}50.0/20.5 & \cellcolor{hbody}49.4/20.9 & \cellcolor{hbody}50.1/22.7 & \cellcolor{hbody}59.9/2.7 & \cellcolor{hbody}50.0/49.5 & \cellcolor{hbody}50.0/\hsecond{49.9} & \cellcolor{hbody}49.9/48.9 & \cellcolor{vbody}80.7/59.3 & \cellcolor{vbody}52.3/21.0 & \cellcolor{vbody}52.9/20.0 & \cellcolor{vbody}53.3/19.9 & \cellcolor{vbody}58.5/0.3 & \cellcolor{vbody}49.9/\vsecond{49.6} & \cellcolor{vbody}50.0/\vbest{50.0} & \cellcolor{vbody}50.2/40.4 \\
Gemma-3-27B & 27 & 54.3/31.3 & \cellcolor{hbody}65.9/15.3 & \cellcolor{hbody}50.1/45.6 & \cellcolor{hbody}49.8/44.3 & \cellcolor{hbody}50.3/42.4 & \cellcolor{hbody}61.1/11.0 & \cellcolor{hbody}49.9/36.5 & \cellcolor{hbody}50.2/41.1 & \cellcolor{hbody}49.8/31.5 & \cellcolor{vbody}70.7/26.6 & \cellcolor{vbody}53.3/29.4 & \cellcolor{vbody}52.5/37.5 & \cellcolor{vbody}52.8/30.5 & \cellcolor{vbody}58.6/4.6 & \cellcolor{vbody}49.9/23.1 & \cellcolor{vbody}50.2/31.2 & \cellcolor{vbody}50.1/47.5 \\
\midrule
\rowcolor{groupgray}
\multicolumn{19}{c}{\textbf{Specialized Spatial Reasoning Models}} \\
\midrule
SpaceQwen2.5-VL-3B\citep{chen2024spatialvlm} & 18 & 58.2/32.7 & \cellcolor{hbody}95.4/94.6 & \cellcolor{hbody}49.9/6.4 & \cellcolor{hbody}49.5/2.6 & \cellcolor{hbody}50.1/2.5 & \cellcolor{hbody}61.4/8.1 & \cellcolor{hbody}49.9/47.5 & \cellcolor{hbody}49.8/46.6 & \cellcolor{hbody}50.0/48.1 & \cellcolor{vbody}94.0/92.5 & \cellcolor{vbody}51.9/5.6 & \cellcolor{vbody}52.7/5.3 & \cellcolor{vbody}52.7/5.2 & \cellcolor{vbody}58.9/0.2 & \cellcolor{vbody}49.7/48.8 & \cellcolor{vbody}49.7/48.4 & \cellcolor{vbody}50.0/49.9 \\
SpaceLLaVA-13B\citep{chen2024spatialvlm} & 26 & 55.2/35.0 & \cellcolor{hbody}79.8/49.2 & \cellcolor{hbody}50.1/27.7 & \cellcolor{hbody}49.9/27.3 & \cellcolor{hbody}49.5/28.1 & \cellcolor{hbody}59.1/3.2 & \cellcolor{hbody}50.1/43.6 & \cellcolor{hbody}50.1/42.9 & \cellcolor{hbody}49.8/43.2 & \cellcolor{vbody}72.7/37.3 & \cellcolor{vbody}50.9/50.0 & \cellcolor{vbody}50.2/50.0 & \cellcolor{vbody}50.1/50.0 & \cellcolor{vbody}58.4/0.0 & \cellcolor{vbody}50.0/\vbest{50.0} & \cellcolor{vbody}50.0/\vbest{50.0} & \cellcolor{vbody}50.0/39.3 \\
SpatialThinker-3B\citep{batra2025spatialthinker} & 14 & 58.6/27.4 & \cellcolor{hbody}96.7/97.1 & \cellcolor{hbody}49.3/0.0 & \cellcolor{hbody}49.5/0.2 & \cellcolor{hbody}50.0/0.5 & \cellcolor{hbody}63.6/35.2 & \cellcolor{hbody}49.6/20.2 & \cellcolor{hbody}49.9/20.1 & \cellcolor{hbody}50.0/20.1 & \cellcolor{vbody}94.1/90.2 & \cellcolor{vbody}51.9/10.4 & \cellcolor{vbody}53.8/17.8 & \cellcolor{vbody}53.8/19.6 & \cellcolor{vbody}60.3/4.1 & \cellcolor{vbody}49.7/20.0 & \cellcolor{vbody}49.5/16.1 & \cellcolor{vbody}49.9/46.2 \\
SpatialLadder-3B\citep{li2026spatialladder} & 22 & 56.7/27.9 & \cellcolor{hbody}88.5/77.8 & \cellcolor{hbody}50.6/5.6 & \cellcolor{hbody}50.6/6.2 & \cellcolor{hbody}50.2/11.7 & \cellcolor{hbody}59.6/23.5 & \cellcolor{hbody}50.2/28.6 & \cellcolor{hbody}50.1/27.0 & \cellcolor{hbody}50.0/27.2 & \cellcolor{vbody}75.9/45.0 & \cellcolor{vbody}52.3/25.4 & \cellcolor{vbody}53.5/31.7 & \cellcolor{vbody}52.2/36.9 & \cellcolor{vbody}58.6/2.9 & \cellcolor{vbody}50.3/26.2 & \cellcolor{vbody}50.2/25.4 & \cellcolor{vbody}49.9/37.4 \\
Spatial-SSRL-7B\citep{liu2026spatial} & 11 & 59.0/29.4 & \cellcolor{hbody}97.6/98.1 & \cellcolor{hbody}50.1/0.1 & \cellcolor{hbody}50.0/0.1 & \cellcolor{hbody}50.1/0.0 & \cellcolor{hbody}63.8/26.8 & \cellcolor{hbody}50.0/25.6 & \cellcolor{hbody}49.8/27.1 & \cellcolor{hbody}50.0/32.1 & \cellcolor{vbody}90.3/82.6 & \cellcolor{vbody}56.1/10.6 & \cellcolor{vbody}57.0/15.4 & \cellcolor{vbody}57.0/16.4 & \cellcolor{vbody}59.5/3.0 & \cellcolor{vbody}49.1/32.5 & \cellcolor{vbody}49.1/34.4 & \cellcolor{vbody}50.0/49.8 \\
\bottomrule
\end{tabular}%
}
\caption{\textbf{{Main results on ORBIT-3D (\%)}.} Each cell reports Acc/VC@10, with both ``Yes'' and ``No'' accepted for boundary cases. VC@10 denotes the proportion of configuration groups in which a fixed question is answered correctly in at least 10/12 viewpoints. Overall denotes the aggregate score, and models are ranked by overall Acc. \textbf{Bold} and \underline{underlined} values indicate the best and second-best results, respectively.}
\label{tab:combined-horizontal-vertical-colored}
\end{table*}

\subsection{Evaluation Models}
\label{sec:setup}

We evaluate a comprehensive set of vision-language models spanning families, scales, and training objectives: general-purpose models from the Qwen (Qwen2.5-VL, Qwen3-VL)~\citep{bai2023qwen,wu2025qwen,bai2025qwen3}, InternVL3.5~\citep{wang2025internvl3}, LLaVA (LLaVA-NeXT, LLaVA-OneVision)~\citep{li2024llava,li2024llava-1}, and Gemma-3 families~\citep{team2025gemma}, together with specialized spatial reasoning models (SpatialThinker~\citep{batra2025spatialthinker}, SpaceQwen~\citep{chen2024spatialvlm}, SpatialLadder~\citep{li2026spatialladder}, SpaceLLaVA~\citep{chen2024spatialvlm}, and Spatial-SSRL~\citep{liu2026spatial}). We also test proprietary models, GPT-5.6-Luna~\citep{singh2025openai}, Claude-Sonnet-5, Claude-Sonnet-5.5, Gemini-2.5-Flash, Gemini-3.8-Flash, Gemini-4-Argon~\citep{team2023gemini,comanici2025gemini}. All models are evaluated under the same protocol: one RGB image and one question per query. We also report random and blind baselines. Details of the evaluation protocol and reproducibility for each model are provided in the supplementary material.

\subsection{Main Findings}
We first ask whether VLMs can reason beyond their own viewpoint. We then examine cross-view correctness, the reliability of part-centered judgments, and response biases on object- and part-centered questions where accuracy is near chance.

\emph{i)}~\textbf{Do VLMs identify spatial relationships beyond their own viewpoint?} We evaluate position and orientation judgments relative to the viewer, a whole object, or its head and body across systematically sampled camera viewpoints in both horizontal and vertical scenes. As shown in \cref{tab:combined-horizontal-vertical-colored}, the capabilities vary substantially between models. Several frontier commercial models demonstrate the ability to reason beyond their own perspective, anchoring spatial judgments to whole objects and even their individual parts. For example, the top-performing model, Gemini-4-Argon, can reason beyond its own perspective about object- and part-centered spatial relationships in horizontal scenes, but its performance on orientation tasks in vertical scenes is uneven: it reasons reasonably well about head-centered relations but performs close to chance on object- and body-centered ones. Meanwhile, most other models perform well in viewer-centered position relations, but fail to reason effectively about object- and part-centered relations. Some models, such as Gemma-3-4B, struggle even with viewer-centered spatial relations. Moreover, a notable gap is that models generally struggle more with orientation tasks than with position tasks, which is consistent with observations reported in prior work~\citep{ma20253dsrbench,goral2026beyond}. Overall, the ability to reason beyond the model's own viewpoint varies considerably among models and is sensitive to task type and scene configuration.

\emph{ii)}~\textbf{Can VLMs correctly update viewer-centered judgments across viewpoints while preserving object-centered ones?} To disentangle viewer-centered and object-centered spatial relationships, we fix the scene configuration and systematically sample camera viewpoints. Under this setup, the ground-truth answers to viewer-centered questions change with the viewpoint, whereas those to object-centered questions remain invariant. We use VC@$10$ to assess the cross-view reliability of both viewer- and object-centered judgments. As shown in \cref{tab:combined-horizontal-vertical-colored}, most models remain reliable in viewer-centered position judgments but become considerably less reliable in object-centered ones, and generally perform better in position tasks than in orientation tasks. Only a few models achieve high VC@$10$ on both viewer- and object-centered questions, and even for these models, this capability does not yet extend to all tasks and scene types such as Gemini-4-Argon. Overall, while a few models can correctly respond to viewpoint changes and preserve object-centered judgments under certain conditions, this capability remains unstable.


\emph{iii)}~\textbf{Can VLMs reliably judge head- and body-centered relations under independent head rotation?} We focus our analysis on the three models that perform substantially above chance on part-centered questions: Gemini-4-Argon, Gemini-3.8-Flash, and Claude-Sonnet-5.5. We match samples by scene configuration and camera viewpoint, retaining only groups in which the model answers all canonical-pose object-centered questions correctly. On these groups, HPA, BPA, and CPJA assess whether head- and body-centered judgments remain correct after independent head rotations, separately and jointly (\cref{metrics}). As shown in \cref{tab:part-pose-joint}, the three models exhibit distinct failure modes. For Claude-Sonnet-5.5, HPA is generally lower than BPA, indicating that tracking changes in head-centered relations is more challenging for it than maintaining body-centered judgments. In contrast, both Gemini models achieve higher HPA than BPA on orientation tasks in vertical scenes, suggesting that they track head rotations relatively well, but that these rotations may interfere with their body-centered judgments. In horizontal scenes, Gemini-4-Argon achieves lower HPA than BPA, indicating that it largely preserves its body-centered judgments, whereas Gemini-3.8-Flash shows comparable HPA and BPA. Overall, although all three models can reason beyond their own viewpoint, they still struggle to reliably reason about part-centered spatial relationships.

\definecolor{posebestbg}{RGB}{137,190,154}
\definecolor{posesecondbg}{RGB}{211,232,217}
\begin{table}[t]
\centering
\small
\setlength{\tabcolsep}{3pt}
\renewcommand{\arraystretch}{0.95}
\resizebox{\columnwidth}{!}{%
\begin{tabular}{lccccccccc}
\toprule
\multirow{3}{*}{Model}
& \multicolumn{6}{c}{Horizontal}
& \multicolumn{3}{c}{Vertical} \\
\cmidrule(lr){2-7}\cmidrule(lr){8-10}
& \multicolumn{3}{c}{Position}
& \multicolumn{3}{c}{Orientation}
& \multicolumn{3}{c}{Orientation} \\
\cmidrule(lr){2-4}\cmidrule(lr){5-7}\cmidrule(lr){8-10}
& HPA & BPA & CPJA
& HPA & BPA & CPJA
& HPA & BPA & CPJA \\
\midrule
Random Baseline
& 6.3 & 6.3 & 0.4
& 6.3 & 6.3 & 0.4
& 6.3 & 6.3 & 0.4 \\
\midrule
Claude-Sonnet-5.5
& 15.4
& \cellcolor{posesecondbg}\underline{59.2}
& 5.8
& 8.8
& \cellcolor{posesecondbg}\underline{40.5}
& 1.6
& 13.6
& \cellcolor{posebestbg}\textbf{33.7}
& 3.6 \\

Gemini-3.8-Flash
& \cellcolor{posesecondbg}\underline{39.9}
& 41.2
& \cellcolor{posesecondbg}\underline{14.3}
& \cellcolor{posesecondbg}\underline{22.8}
& 25.2
& \cellcolor{posesecondbg}\underline{5.6}
& \cellcolor{posesecondbg}\underline{49.9}
& 23.3
& \cellcolor{posesecondbg}\underline{19.5} \\

Gemini-4-Argon
& \cellcolor{posebestbg}\textbf{51.0}
& \cellcolor{posebestbg}\textbf{81.9}
& \cellcolor{posebestbg}\textbf{40.5}
& \cellcolor{posebestbg}\textbf{40.0}
& \cellcolor{posebestbg}\textbf{60.8}
& \cellcolor{posebestbg}\textbf{22.8}
& \cellcolor{posebestbg}\textbf{68.1}
& \cellcolor{posesecondbg}\underline{33.4}
& \cellcolor{posebestbg}\textbf{27.8} \\

\bottomrule
\end{tabular}%
}
\caption{\textbf{Conditional part-pose reliability (\%).} \textbf{Bold} and \underline{underlined} values indicate the best and second-best results, respectively.}
\label{tab:part-pose-joint}
\end{table}

\begin{figure}
  \centering
  \includegraphics[width=\linewidth]{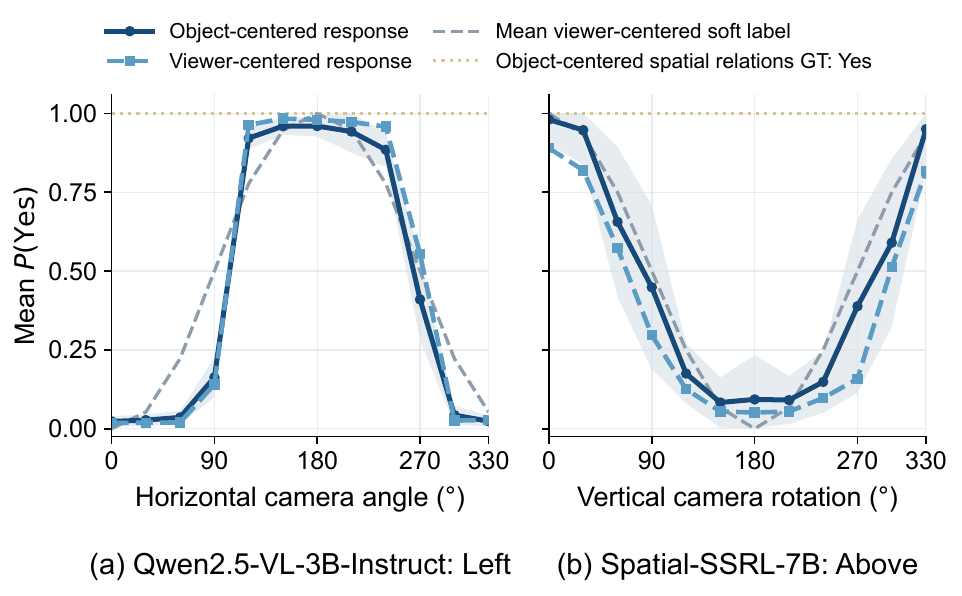}
  \caption{\textbf{Viewpoint-conditioned object-centered responses.} Mean ($p(\text{yes})$) for matched object- and viewer-centered questions across camera angles. Shaded bands indicate one standard deviation above and below the mean object-centered response at each camera angle.}
  \label{fig:object-response}
\end{figure}

\emph{iv)}~\textbf{Is near-chance performance on object- and part-centered questions merely random guessing?} For open-source models and specialized spatial reasoning models, we plot cross-view response curves using the normalized probability of the ``Yes'' answer, $p(\text{yes})$, to examine how their response tendencies vary with the camera viewpoint. In addition, based on the final answers of all models, we analyze whether they exhibit fixed response strategies or relation-term biases. We find that some models answer object-centered position questions as if they were viewer-centered: although the correct answer is viewpoint-invariant, their responses follow the relation as seen by the viewer. \Cref{fig:object-response} illustrates this for Qwen2.5-VL-3B-Instruct (\textit{left}, horizontal orbiting) and Spatial-SSRL-7B (\textit{above}, camera roll). For object-centered questions whose ground truth is always ``Yes'', we compare the average $p(\text{yes})$ with that of the paired viewer-centered questions on the same images at each camera angle. In both cases, the object-centered responses closely track the viewer-centered ones across camera angles, revealing a viewer-centered bias. Other models produce nearly fixed answers or answers largely determined by the relation term in the question. For example, in vertical scenes, SpaceLLaVA-13B answers ``Yes'' to all object- and body-centered orientation questions. On head-centered orientation questions, LLaVA-NeXT-Vicuna-7B almost always answers ``No'' to \textit{facing forward} and ``Yes'' to \textit{facing backward}.

%

\subsection{Comparison with Human Performance}
To compare VLMs with humans in accuracy and cross-view correctness across frames of reference, we conduct a human study on 368 unique image--question pairs sampled from ORBIT-3D, covering the different configurations as evenly as possible. The questions are divided into 16 sets, each consisting of 17 independent core questions and one group of six-view questions to measure cross-view correctness. The six questions within each group are presented non-consecutively to reduce the likelihood that participants recall their earlier answers, which could inflate cross-view correctness. We recruit 64 participants and each set is independently answered by four participants. Five VLMs are evaluated on the same questions for direct comparison. As shown in \cref{tab:human-baseline-viewer-object-part}, in object-centered questions, Gemini-4-Argon and humans achieve an accuracy of 88.9\%, but Gemini-4-Argon falls below the human baseline in both VC@4 and VC@6. In part-centered questions, all five models underperform the human baseline in all three metrics; in particular, Gemini-4-Argon trails the human baseline by 4.1 percentage points in accuracy and by 36.3 percentage points in VC@6. Notably, participants underperform the best model on viewer-centered questions. 
Participant feedback indicates that, although the directional convention adopted in the benchmark was explained before the study, some participants still relied on their own familiar interpretations of directions and spatial relations. This suggests that future work may further examine how humans understand and use spatial relations, which could help interactive systems interpret users' spatial instructions more accurately. Overall, on this evaluation subset, the best model matches the human baseline in object-centered accuracy but trails in cross-view correctness, especially on part-centered questions. Details on the human study are provided in the supplementary material.

%

%
%

\definecolor{forbestblue}{HTML}{BCD9F4}
\definecolor{forhumanblue}{HTML}{EEF6FD}
\newcommand{\forcellbest}[1]{\cellcolor{forbestblue}\textbf{#1}}
\begin{table}[t]
\centering
\scriptsize
\setlength{\tabcolsep}{2pt}
\resizebox{\columnwidth}{!}{%
\begin{tabular}{lccccccccc}
\toprule
& \multicolumn{3}{c}{Viewer-Centered}
& \multicolumn{3}{c}{Object-Centered}
& \multicolumn{3}{c}{Part-Centered} \\
\cmidrule(lr){2-4}\cmidrule(lr){5-7}\cmidrule(lr){8-10}
Model
& Acc & VC@4 & VC@6
& Acc & VC@4 & VC@6
& Acc & VC@4 & VC@6 \\
\midrule
Qwen2.5-VL-3B-Instruct
& 73.6 & 75.0 & 25.0
& 37.5 & 25.0 & 0.0
& 52.8 & 12.5 & 12.5 \\
Spatial-SSRL-7B
& 80.6 & 75.0 & 25.0
& 44.4 & 25.0 & 25.0
& 51.4 & 37.5 & 25.0 \\
Claude-Sonnet-5.5
& 83.3 & 75.0 & 50.0
& 69.4 & 50.0 & 0.0
& 54.9 & 50.0 & 12.5 \\
Gemini-3.8-Flash
& 87.5 & \forcellbest{100.0} & \forcellbest{100.0}
& 75.0 & 75.0 & 50.0
& 72.2 & 75.0 & 37.5 \\
Gemini-4-Argon
& \forcellbest{91.7} & \forcellbest{100.0} & \forcellbest{100.0}
& \forcellbest{88.9} & 75.0 & 50.0
& 84.7 & 87.5 & 50.0 \\
\midrule
\rowcolor{forhumanblue}
\textbf{Human}
& 83.5 & 72.0 & 42.4
& \forcellbest{88.9} & \forcellbest{87.5} & \forcellbest{69.4}
& \forcellbest{88.8} & \forcellbest{90.3} & \forcellbest{86.3} \\
\bottomrule
\end{tabular}%
}
\caption{\textbf{Model and human performance by frame of reference (\%).} VC@$4$ and VC@$6$ report the percentages of groups with at least four and all six views answered correctly, respectively.}
\label{tab:human-baseline-viewer-object-part}
\end{table}

\section{Probing of Open-Source Models}
\label{sec:probing}

\definecolor{gemdark}{RGB}{167,201,228}
\definecolor{qthreedark}{RGB}{173,211,183}
\definecolor{qsevendark}{RGB}{235,200,157}
\newcommand{\probebest}[2]{\cellcolor{#1}\textbf{#2}}
\begin{table}[b]
\centering
\scriptsize
\setlength{\tabcolsep}{2pt}
\renewcommand{\arraystretch}{1.0}
\resizebox{\columnwidth}{!}{%
\begin{tabular}{llcccccccc}
\toprule
\multirow{3}{*}{Model}
& \multirow{3}{*}{Split}
& \multicolumn{4}{c}{Position}
& \multicolumn{4}{c}{Orientation} \\
\cmidrule(lr){3-6}\cmidrule(lr){7-10}
& &
\multirow{2}{*}{Linear}
& \multirow{2}{*}{MLP}
& \multicolumn{2}{c}{Failed $\cap$}
& \multirow{2}{*}{Linear}
& \multirow{2}{*}{MLP}
& \multicolumn{2}{c}{Failed $\cap$} \\
\cmidrule(lr){5-6}\cmidrule(lr){9-10}
& & & & Linear & MLP
& & & Linear & MLP \\
\midrule

\multirow{5}{*}{\shortstack[c]{
Gemma-3-4B\\
Failure:\\
Pos: 13/13\\
Orient: 13/13}}
& Scene ID
& \probebest{gemdark}{13/13}
& \probebest{gemdark}{13/13}
& \probebest{gemdark}{13/13}
& \probebest{gemdark}{13/13}
& 1/13 & 2/13 & 1/13 & 2/13 \\

& Camera Viewpoint
& 9/13 & 9/13 & 9/13 & 9/13
& \probebest{gemdark}{2/13}
& 2/13
& \probebest{gemdark}{2/13}
& 2/13 \\

& Target Object
& 11/13
& \probebest{gemdark}{13/13}
& 11/13
& \probebest{gemdark}{13/13}
& 0/13 & 0/13 & 0/13 & 0/13 \\

& Reference Object
& 7/13 & 8/13 & 7/13 & 8/13
& \probebest{gemdark}{2/13}
& \probebest{gemdark}{3/13}
& \probebest{gemdark}{2/13}
& \probebest{gemdark}{3/13} \\

& Support Object
& 5/13 & 10/13 & 5/13 & 10/13
& 1/13 & 1/13 & 1/13 & 1/13 \\
\midrule

\multirow{5}{*}{\shortstack[c]{
Qwen2.5-VL-\\3B-Instruct\\
Failure:\\
Pos: 9/13\\
Orient: 12/13}}
& Scene ID
& \probebest{qthreedark}{13/13}
& \probebest{qthreedark}{13/13}
& \probebest{qthreedark}{9/9}
& \probebest{qthreedark}{9/9}
& 4/13 & 9/13 & 3/12 & 8/12 \\

& Camera Viewpoint
& 9/13 & 9/13 & 5/9 & 5/9
& 4/13 & 6/13 & 3/12 & 5/12 \\

& Target Object
& \probebest{qthreedark}{13/13}
& \probebest{qthreedark}{13/13}
& \probebest{qthreedark}{9/9}
& \probebest{qthreedark}{9/9}
& 2/13 & 3/13 & 1/12 & 2/12 \\

& Reference Object
& 8/13 & 10/13 & 4/9 & 6/9
& \probebest{qthreedark}{6/13}
& \probebest{qthreedark}{11/13}
& \probebest{qthreedark}{5/12}
& \probebest{qthreedark}{10/12} \\

& Support Object
& 12/13
& \probebest{qthreedark}{13/13}
& 8/9
& \probebest{qthreedark}{9/9}
& 4/13 & 6/13 & 3/12 & 5/12 \\
\midrule

\multirow{5}{*}{\shortstack[c]{
Qwen2.5-VL-\\7B-Instruct\\
Failure:\\
Pos: 7/13\\
Orient: 12/13}}
& Scene ID
& \probebest{qsevendark}{13/13}
& \probebest{qsevendark}{13/13}
& \probebest{qsevendark}{7/7}
& \probebest{qsevendark}{7/7}
& 4/13 & 10/13 & 3/12 & 9/12 \\

& Camera Viewpoint
& 9/13 & 9/13 & 3/7 & 3/7
& 4/13 & 6/13 & 3/12 & 5/12 \\

& Target Object
& \probebest{qsevendark}{13/13}
& \probebest{qsevendark}{13/13}
& \probebest{qsevendark}{7/7}
& \probebest{qsevendark}{7/7}
& 2/13 & 7/13 & 1/12 & 6/12 \\

& Reference Object
& 8/13 & 10/13 & 2/7 & 4/7
& \probebest{qsevendark}{5/13}
& \probebest{qsevendark}{11/13}
& \probebest{qsevendark}{4/12}
& \probebest{qsevendark}{10/12} \\

& Support Object
& 11/13
& \probebest{qsevendark}{13/13}
& 5/7
& \probebest{qsevendark}{7/7}
& 4/13 & 9/13 & 3/12 & 8/12 \\
\bottomrule
\end{tabular}%
}
\caption{\textbf{Behavioral failure and probe decodability across splits.} Failed $\cap$ Linear and Failed $\cap$ MLP report
the corresponding fractions among targets classified as behavioral failures.}
\label{tab:probe-full-splits}
\end{table}

The behavioral experiments show that nearly all evaluated open-source models achieve near-chance accuracy on object- and part-centered spatial reasoning, but a wrong answer does not imply a missing representation: a model may encode a spatial relation internally yet fail to express it in its output. We therefore ask: \textbf{can spatial relations that models fail on behaviorally be decoded from their hidden states, and how does this vary across tasks, models, and data splits?} We use linear and MLP probes to evaluate spatial relation decoding in Gemma-3-4B, Qwen2.5-VL-3B-Instruct, and Qwen2.5-VL-7B-Instruct. We pair opposite directions (e.g., left and right) within each scene type, task, and frame of reference, yielding 26 binary targets: 13 for position and 13 for orientation. For a given image, complementary questions have opposite Yes/No answers but share the same spatial relation label, which serves as the probe target. Each data split holds out one factor at test time (scene id, camera viewpoint, or the reference, support, or target object), and thus measures whether the decoded information generalizes along that factor. For each model, behavioral failures (overall behavioral BA $\leq 0.55$) are fixed across splits. A target is \textit{decodable} for a given probe type and split if its final-layer probe BA is $\geq 0.60$.

\Cref{tab:probe-full-splits} shows three findings. First, position is decodable where behavior fails: under the Scene ID split, all 13 position targets are decodable for all three models, even with linear probes. Second, this decodability is not consistent across splits. For example, for the two Qwen models, the number of linearly decodable position targets drops to 9/13 and 8/13 under the Camera Viewpoint and Reference Object splits, respectively. Under the Support Object split, it decreases to 12/13 for Qwen2.5-VL-3B-Instruct and 11/13 for Qwen2.5-VL-7B-Instruct.  Third, orientation is less linearly accessible than position: under the Scene ID split, only 4/13 orientation targets are linearly decodable for either Qwen model, against 9/13 (3B) and 10/13 (7B) with MLP probes. Overall, behavioral failure does not mean the information is absent: position can largely be read out linearly but generalizes only partly to held-out viewpoints and objects, whereas orientation is recovered mainly by nonlinear probes and not all orientation relations are decodable. The split construction and full results are given in the supplementary material.

\section{Conclusion}
\label{sec:conclusion}
We present ORBIT-3D, a benchmark for evaluating whether vision-language models can reason beyond their own viewpoint and ground spatial judgments in whole objects and their parts. Our evaluation reveals a substantial performance gap between frontier proprietary models and both open-source and spatially fine-tuned models. Although a few models can correctly judge object- and part-centered relations, their judgments remain unstable under camera viewpoint changes or independent head rotations, and still fall short of human performance. ORBIT-3D uncovers two types of difficulty that aggregate scores obscure: maintaining correct object-centered judgments across viewpoints, and correctly updating head-centered relations while preserving body-centered judgments after head rotation. These findings provide concrete targets for improving spatial reasoning in VLMs, and ORBIT-3D's controlled design could further help diagnose spatial grounding errors of embodied agents following navigation and manipulation instructions. Future work will diversify the part poses and scene layouts in ORBIT-3D to test whether object- and part-centered spatial reasoning generalizes to broader scenarios.

\section*{LLM Usage Statement}
Consistent with the venue's policy, we disclose that Codex(OpenAI) and Claude(Anthropic) were used only in a limited, assistive capacity under the authors' direction. Specifically, they were used to polish the writing, to help surface candidate related work that the authors then verified against primary sources, and to assist with routine software engineering such as code editing and debugging. All research contributions, including the benchmark design, experiments, analyses, and conclusions, are the authors' own. The authors take full responsibility for the final content of this work, including all text, claims, and artifacts.
{
    \small
    \bibliographystyle{ieeenat_fullname}
    \bibliography{main}

@String{cvpr = {Proc. of the IEEE/CVF Conference on Computer Vision and Pattern Recognition (CVPR)}}

@String{cvprf = {Proc. of the IEEE/CVF Conference on Computer Vision and Pattern Recognition Findings (CVPR-F)}}

@String{cvprw = {Proc. of the IEEE/CVF Conference on Computer Vision and Pattern Recognition Workshops (CVPR-W)}}

@String{eccv = {Proc. of the European Conference on Computer Vision (ECCV)}}

@String{iccv = {Proc. of the IEEE/CVF International Conference on Computer Vision (ICCV)}}

@String{nips = {Proc. of Advances in Neural Information Processing Systems (NeurIPS)}}

@String{nipsw = {Proc. of Advances in Neural Information Processing Systems Workshops}}

@String{iclr = {Proc. of the International Conference on Learning Representations (ICLR)}}

@String{icra = {Proc. of the IEEE International Conference on Robotics and Automation (ICRA)}}

@String{corl = {Proc. of the International Conference on Robot Learning (CoRL)}}

@String{emnlp = {Proc. of the International Conference on Empirical Methods in Natural Language Processing (EMNLP)}}

@String{acl = {Proc. of the Annual Meeting of the Association for Computational Linguistics (ACL)}}

@String{aaai = {Proc. of the AAAI Conference on Artificial Intelligence}}

@String{cogsci = {Proc. of the Annual Conf. of the Cognitive Science Society (CogSci)}}

@article{marr1978representation,
  title={Representation and recognition of the spatial organization of three-dimensional shapes},
  author={Marr, David and Nishihara, Herbert Keith},
  journal={Proceedings of the Royal Society of London. Series B. Biological Sciences},
  volume={200},
  number={1140},
  pages={269--294},
  year={1978},
  publisher={The Royal Society London}
}

@book{levinson2003space,
  title={Space in Language and Cognition: Explorations in Cognitive Diversity},
  author={Levinson, Stephen C.},
  volume={5},
  year={2003},
  publisher={Cambridge University Press}
}

@inproceedings{zhang2024comfort,
  title={Do vision-language models represent space and how? evaluating spatial frame of reference under ambiguities},
  author={Zhang, Zheyuan and Hu, Fengyuan and Lee, Jayjun and Shi, Freda and Kordjamshidi, Parisa and Chai, Joyce and Ma, Ziqiao},
  booktitle=iclr,
  year={2025}
}

@inproceedings{jia2025omnispatial,
  title={{OmniSpatial: Towards Comprehensive Spatial Reasoning Benchmark for Vision Language Models}},
  author={Jia, Mengdi and Qi, Zekun and Zhang, Shaochen and Zhang, Wenyao and Yu, Xinqiang and He, Jiawei and Wang, He and Yi, Li},
  booktitle=iclr,
  year={2026}
}

@inproceedings{goral2026beyond,
  title={Beyond recognition: Evaluating visual perspective taking in vision language models},
  author={G{\'o}ral, Gracjan and Ziarko, Alicja and Milos, Piotr and Nauman, Michal and Wolczyk, Maciej and Kosinski, Michal},
  booktitle=cvprf,
  year={2026}
}

@inproceedings{zhang2025spinbench,
  title={{SpinBench: Perspective and Rotation as a Lens on Spatial Reasoning in VLMs}},
  author={Zhang, Yuyou and Corcodel, Radu and Hori, Chiori and Cherian, Anoop and Zhao, Ding},
  booktitle=iclr,
  year={2026}
}

@inproceedings{wang2025spatial457,
  title={{Spatial457: A Diagnostic Benchmark for 6D Spatial Reasoning of Large Multimodal Models}},
  author={Wang, Xingrui and Ma, Wufei and Zhang, Tiezheng and de Melo, Celso M. and Chen, Jieneng and Yuille, Alan},
  booktitle=cvpr,
  year={2025}
}

@inproceedings{yin2025mindcube,
  title={Spatial mental modeling from limited views},
  author={Yin, Baiqiao and Wang, Qineng and Zhang, Pingyue and Zhang, Jianshu and Wang, Kangrui and Wang, Zihan and Zhang, Jieyu and Chandrasegaran, Keshigeyan and Liu, Han and Krishna, Ranjay and others},
  booktitle={ICCV Workshop on Structural Priors for Vision},
  year={2025}
}

@inproceedings{xue2025reasoning,
  title={Reasoning Path and Latent State Analysis for Multi-view Visual Spatial Reasoning: A Cognitive Science Perspective},
  author={Xue, Qiyao and Liu, Weichen and Wang, Shiqi and Wang, Haoming and Wu, Yuyang and Gao, Wei},
  booktitle=eccv,
  year={2026}
}

@article{flavell1981young,
  title={Young children's knowledge about visual perception: Further evidence for the Level 1--Level 2 distinction.},
  author={Flavell, John H and Everett, Barbara A and Croft, Karen and Flavell, Eleanor R},
  journal={Developmental Psychology},
  volume={17},
  number={1},
  pages={99},
  year={1981},
  publisher={American Psychological Association}
}

@inproceedings{xu2026citycube,
  title={{CityCube: Benchmarking Cross-view Spatial Reasoning on Vision-Language Models in Urban Environments}},
  author={Xu, Haotian and Hu, Yue and Zhu, Zhengqiu and Gao, Chen and Wang, Ziyou and Rao, Junreng and Lu, Wenhao and Li, Weishi and Yin, Quanjun and Li, Yong},
  booktitle=acl,
  year={2026}
}

@article{bai2023qwen,
  title={{Qwen-VL: A Versatile Vision-Language Model for Understanding, Localization, Text Reading, and Beyond}},
  author={Bai, Jinze and Bai, Shuai and Yang, Shusheng and Wang, Shijie and Tan, Sinan and Wang, Peng and Lin, Junyang and Zhou, Chang and Zhou, Jingren},
  journal={arXiv preprint arXiv:2308.12966},
  year={2023}
}

@inproceedings{kamath2023s,
  title={What’s “up” with vision-language models? investigating their struggle with spatial reasoning},
  author={Kamath, Amita and Hessel, Jack and Chang, Kai-Wei},
  booktitle=emnlp,
  year={2023}
}

@inproceedings{chen2024spatialvlm,
  title={{SpatialVLM: Endowing Vision-Language Models with Spatial Reasoning Capabilities}},
  author={Chen, Boyuan and Xu, Zhuo and Kirmani, Sean and Ichter, Brain and Sadigh, Dorsa and Guibas, Leonidas and Xia, Fei},
  booktitle=cvpr,
  year={2024}
}

@inproceedings{cheng2024spatialrgpt,
  title={{SpatialRGPT: Grounded Spatial Reasoning in Vision-Language Models}},
  author={Cheng, An-Chieh and Yin, Hongxu and Fu, Yang and Guo, Qiushan and Yang, Ruihan and Kautz, Jan and Wang, Xiaolong and Liu, Sifei},
  booktitle=nips,
  year={2024}
}

@inproceedings{li2025viewspatial,
  title={{ViewSpatial-Bench:Evaluating Multi-perspective Spatial Localization in Vision-Language Models}},
  author={Li, Dingming and Li, Hongxing and Wang, Zixuan and Yan, Yuchen and Zhang, Hang and Chen, Siqi and Hou, Guiyang and Jiang, Shengpei and Zhang, Wenqi and Shen, Yongliang and Weiming Lu and Yueting Zhuan},
  booktitle=eccv,
  year={2026}
}

@inproceedings{ma20253dsrbench,
  title={{3DSRBench: A Comprehensive 3D Spatial Reasoning Benchmark}},
  author={Ma, Wufei and Chen, Haoyu and Zhang, Guofeng and Chou, Yu-Cheng and Chen, Jieneng and de Melo, Celso M. and Yuille, Alan},
  booktitle=iccv,
  year={2025}
}

@inproceedings{li2026spatialladder,
  title={{SpatialLadder: Progressive Training for Spatial Reasoning in Vision-Language Models}},
  author={Li, Hongxing and Li, Dingming and Wang, Zixuan and Yan, Yuchen and Wu, Hang and Zhang, Wenqi and Shen, Yongliang and Lu, Weiming and Xiao, Jun and Zhuang, Yueting},
  booktitle=iclr,
  year={2026}
}

@inproceedings{liu2026spatial,
  title={{Spatial-SSRL: Enhancing Spatial Understanding via Self-Supervised Reinforcement Learning}},
  author={Liu, Yuhong and Zhang, Beichen and Zang, Yuhang and Cao, Yuhang and Xing, Long and Dong, Xiaoyi and Duan, Haodong and Lin, Dahua and Wang, Jiaqi},
  booktitle=cvpr,
  year={2026}
}

@inproceedings{cai2025spatialbot,
  title={Spatialbot: Precise spatial understanding with vision language models},
  author={Cai, Wenxiao and Ponomarenko, Iaroslav and Yuan, Jianhao and Li, Xiaoqi and Yang, Wankou and Dong, Hao and Zhao, Bo},
  booktitle=icra,
  year={2025}
}

@inproceedings{batra2025spatialthinker,
  title={{SpatialThinker: Reinforcing 3D Reasoning in Multimodal LLMs via Spatial Rewards}},
  author={Batra, Hunar and Tu, Haoqin and Chen, Hardy and Lin, Yuanze and Xie, Cihang and Clark, Ronald},
  booktitle=nipsw,
  year={2025}
}

@inproceedings{ma2026spatialreasoner,
  title={{SpatialReasoner: Towards Explicit and Generalizable 3D Spatial Reasoning}},
  author={Ma, Wufei and Chou, Yu-Cheng and Liu, Qihao and Wang, Xingrui and de Melo, Celso M. and Xie, Jianwen and Yuille, Alan},
  booktitle=nips,
  year={2026}
}

@inproceedings{ma2025spatialllm,
  title={{SpatialLLM: A Compound 3D-Informed Design towards Spatially-Intelligent Large Multimodal Models}},
  author={Ma, Wufei and Ye, Luoxin and de Melo, Celso M. and Yuille, Alan and Chen, Jieneng},
  booktitle=cvpr,
  year={2025}
}

@inproceedings{zhou2026roborefer,
  title={{RoboRefer: Towards Spatial Referring with Reasoning in Vision-Language Models for Robotics}},
  author={Zhou, Enshen and An, Jingkun and Chi, Cheng and Han, Yi and Rong, Shanyu and Zhang, Chi and Wang, Pengwei and Wang, Zhongyuan and Huang, Tiejun and Sheng, Lu and Shanghang Zhang},
  booktitle=nips,
  year={2025}
}

@inproceedings{tong2024cambrian,
  title={{Cambrian-1: A Fully Open, Vision-Centric Exploration of Multimodal LLMs}},
  author={Tong, Shengbang and Brown, Ellis and Wu, Penghao and Woo, Sanghyun and Middepogu, Manoj and Akula, Sai C and Yang, Jihan and Yang, Shusheng and Iyer, Adithya and Pan, Xichen and Ziteng Wang and Rob Fergus and Yann LeCun and Saining Xie},
  booktitle=nips,
  year={2024}
}

@article{li2024llava,
  title={Llava-next-interleave: Tackling multi-image, video, and 3d in large multimodal models},
  author={Li, Feng and Zhang, Renrui and Zhang, Hao and Zhang, Yuanhan and Li, Bo and Li, Wei and Ma, Zejun and Li, Chunyuan},
  journal={arXiv preprint arXiv:2407.07895},
  year={2024}
}

@article{li2024llava-1,
  title={Llava-onevision: Easy visual task transfer},
  author={Li, Bo and Zhang, Yuanhan and Guo, Dong and Zhang, Renrui and Li, Feng and Zhang, Hao and Zhang, Kaichen and Zhang, Peiyuan and Li, Yanwei and Liu, Ziwei and others},
  journal={arXiv preprint arXiv:2408.03326},
  year={2024}
}

@article{wu2025qwen,
  title={Qwen-image technical report},
  author={Wu, Chenfei and Li, Jiahao and Zhou, Jingren and Lin, Junyang and Gao, Kaiyuan and Yan, Kun and Yin, Sheng-ming and Bai, Shuai and Xu, Xiao and Chen, Yilei and others},
  journal={arXiv preprint arXiv:2508.02324},
  year={2025}
}

@article{bai2025qwen3,
  title={{Qwen3-VL Technical Report}},
  author={Bai, Shuai and Cai, Yuxuan and Chen, Ruizhe and Chen, Keqin and Chen, Xionghui and Cheng, Zesen and Deng, Lianghao and Ding, Wei and Gao, Chang and Ge, Chunjiang and others},
  journal={arXiv preprint arXiv:2511.21631},
  year={2025}
}

@article{wang2025internvl3,
  title={{InternVL3.5: Advancing Open-Source Multimodal Models in Versatility, Reasoning, and Efficiency}},
  author={Wang, Weiyun and Gao, Zhangwei and Gu, Lixin and Pu, Hengjun and Cui, Long and Wei, Xingguang and Liu, Zhaoyang and Jing, Linglin and Ye, Shenglong and Shao, Jie and others},
  journal={arXiv preprint arXiv:2508.18265},
  year={2025}
}

@article{singh2025openai,
  title={{OpenAI GPT-5 System Card}},
  author={Singh, Aaditya and Fry, Adam and Perelman, Adam and Tart, Adam and Ganesh, Adi and El-Kishky, Ahmed and McLaughlin, Aidan and Low, Aiden and Ostrow, AJ and Ananthram, Akhila and others},
  journal={arXiv preprint arXiv:2601.03267},
  year={2025}
}

@inproceedings{johnson2017clevr,
  title={{CLEVR: A Diagnostic Dataset for Compositional Language and Elementary Visual Reasoning}},
  author={Johnson, Justin and Hariharan, Bharath and Van Der Maaten, Laurens and Fei-Fei, Li and Lawrence Zitnick, C. and Girshick, Ross},
  booktitle=cvpr,
  year={2017}
}

@article{team2023gemini,
  title={{Gemini: a family of highly capable multimodal models}},
  author={Team, Gemini and Anil, Rohan and Borgeaud, Sebastian and Alayrac, Jean-Baptiste and Yu, Jiahui and Soricut, Radu and Schalkwyk, Johan and Dai, Andrew M and Hauth, Anja and Millican, Katie and others},
  journal={arXiv preprint arXiv:2312.11805},
  year={2023}
}

@article{comanici2025gemini,
  title={{Gemini 2.5: Pushing the Frontier with Advanced Reasoning, Multimodality, Long Context, and Next Generation Agentic Capabilities}},
  author={Comanici, Gheorghe and Bieber, Eric and Schaekermann, Mike and Pasupat, Ice and Sachdeva, Noveen and Dhillon, Inderjit and Blistein, Marcel and Ram, Ori and Zhang, Dan and Rosen, Evan and others},
  journal={arXiv preprint arXiv:2507.06261},
  year={2025}
}

@article{team2025gemma,
  title={{Gemma 3 technical report}},
  author={Team, Gemma and Kamath, Aishwarya and Ferret, Johan and Pathak, Shreya and Vieillard, Nino and Merhej, Ramona and Perrin, Sarah and Matejovicova, Tatiana and Ram{\'e}, Alexandre and Rivi{\`e}re, Morgane and others},
  journal={arXiv preprint arXiv:2503.19786},
  year={2025}
}

@inproceedings{huang2024rekep,
  title={{ReKep: Spatio-Temporal Reasoning of Relational Keypoint Constraints for Robotic Manipulation}},
  author={Huang, Wenlong and Wang, Chen and Li, Yunzhu and Zhang, Ruohan and Fei-Fei, Li},
  booktitle=corl,
  year={2024}
}

@inproceedings{scofano2025following,
  title={Following the human thread in social navigation},
  author={Scofano, Luca and Sampieri, Alessio and Campari, Tommaso and Sacco, Valentino and Spinelli, Indro and Ballan, Lamberto and Galasso, Fabio},
  booktitle=iclr,
  year={2025}
}

@inproceedings{ziliotto2025tango,
  title={{TANGO: Training-free Embodied AI Agents for Open-world Tasks}},
  author={Ziliotto, Filippo and Campari, Tommaso and Serafini, Luciano and Ballan, Lamberto},
  booktitle=cvpr,
  year={2025}
}

@inproceedings{li2025survey,
  title={A survey of state of the art large vision language models: Alignment, benchmark, evaluations and challenges},
  author={Li, Zongxia and Wu, Xiyang and Du, Hongyang and Liu, Fuxiao and Nghiem, Huy and Shi, Guangyao},
  booktitle=cvprw,
  year={2025}
}

@article{shusterman2016frames,
  title={Frames of reference in spatial language acquisition},
  author={Shusterman, Anna and Li, Peggy},
  journal={Cognitive Psychology},
  volume={88},
  pages={115--161},
  year={2016},
  publisher={Elsevier}
}

@inproceedings{ho1995interaction,
  title={The interaction of spatial reference frames and hierarchical object representations: A computational investigation of drawing in hemispatial neglect},
  author={Ho, Jeffrey Beng-Hee and Behrmann, Marlene and Plaut, David C.},
  booktitle=cogsci,
  year={1995}
}

@inproceedings{ke2026view2space,
  title={View2space: Studying multi-view visual reasoning from sparse observations},
  author={Ke, Fucai and Cai, Zhixi and Li, Boying and Chen, Long and Lin, Beibei and Wang, Weiqing and Haghighi, Pari Delir and Haffari, Gholamreza and Rezatofighi, Hamid},
  booktitle=eccv,
  year={2026}
}

@inproceedings{kim2026diagnosing,
  title={Diagnosing Spatial Consistency across Perspectives and Viewpoints in Large Vision-Language Models},
  author={Kim, Yoonji and Kim, Jieun and Jeong, Yujin and Cho, Sung-Bae},
  booktitle=acl,
  year={2026}
}

@inproceedings{xiao2026spatialtree,
  title={{SpatialTree: How Spatial Intelligence Branches Out in MLLMs}},
  author={Xiao, Yuxi and Li, Longfei and Yan, Shen and Liu, Xinhang and Peng, Sida and Wei, Yunchao and Zhou, Xiaowei and Kang, Bingyi},
  booktitle=cvpr,
  year={2026}
}

@inproceedings{wu2026spatialscore,
  title={Spatialscore: Towards comprehensive evaluation for spatial intelligence},
  author={Wu, Haoning and Huang, Xiao and Chen, Yaohui and Zhang, Ya and Wang, Yanfeng and Xie, Weidi},
  booktitle=cvpr,
  year={2026}
}

@inproceedings{xie2026spatialqa,
  title={Spatialqa: A benchmark for evaluating spatial logical reasoning in vision-language models},
  author={Xie, Yuechen and Zhang, Xiaoyan and Shan, Yicheng and Hao, Zhu and Tang, Rui and Wei, Rong and Song, Mingli and Wan, Yuanyu and Song, Jie},
  booktitle=cvpr,
  pages={2645--2657},
  year={2026}
}

@inproceedings{wang2026infinibench,
  title={Infinibench: Infinite benchmarking for visual spatial reasoning with customizable scene complexity},
  author={Wang, Haoming and Xue, Qiyao and Gao, Wei},
  booktitle=cvpr,
  year={2026}
}

@inproceedings{guo2026beyond,
  title={Beyond single-view sufficiency: Cvbench for cross-view human understanding},
  author={Guo, Tianchen and Liu, Chen and Yu, Xin},
  booktitle=cvpr,
  year={2026}
}

@article{jeong2026learning,
  title={Learning Multi-View Spatial Reasoning from Cross-View Relations},
  author={Jeong, Suchae and Song, Jaehwi and Lee, Haeone and Kim, Hanna and Kim, Jian and Lee, Dongjun and Shin, Dong Kyu and Kim, Changyeon and Hahm, Dongyoon and Jin, Woogyeol and others},
  journal={arXiv preprint arXiv:2603.27967},
  year={2026}
}

@inproceedings{wang2026spatialvid,
  title={Spatialvid: A large-scale video dataset with spatial annotations},
  author={Wang, Jiahao and Yuan, Yufeng and Zheng, Rujie and Lin, Youtian and Gao, Jian and Chen, Lin-Zhuo and Bao, Yajie and Zeng, Chang and Zhou, Yanxi and Long, Xiao-Xiao and others},
  booktitle=cvpr,
  year={2026}
}

@inproceedings{yu2026thinking,
  title={Thinking in 360deg: Humanoid visual search in the wild},
  author={Yu, Heyang and Han, Yinan and Zhang, Xiangyu and Yin, Baiqiao and Chang, Bowen and Han, Xiangyu and Liu, Xinhao and Zhang, Jing and Pavone, Marco and Feng, Chen and others},
  booktitle=cvpr,
  year={2026}
}

@article{liu2026direction,
  title={Direction-aware 3D Large Multimodal Models},
  author={Liu, Quan and Xuan, Weihao and Wang, Junjue and Yokoya, Naoto and Shao, Ling and Lu, Shijian},
  journal=cvpr,
  year={2026}
}

@inproceedings{huang2026ord,
  title={{ORD: Object-Relation Decoupling for Generalized 3D Visual Grounding}},
  author={Huang, Ronggang and Meng, Fansen and Zhang, Huaidong and Xu, Xuemiao},
  booktitle=cvpr,
  year={2026}
}

@article{jang2026keep,
  title={Keep it SymPL: Symbolic Projective Layout for Allocentric Spatial Reasoning in Vision-Language Models},
  author={Jang, Jaeyun and Shin, Seunghui and Park, Taeho and Hwang, Hyoseok},
  journal=cvpr,
  year={2026}
}

@inproceedings{chen2026geometrically,
  title={Geometrically-constrained agent for spatial reasoning},
  author={Chen, Zeren and Lu, Xiaoya and Zheng, Zhijie and Li, Pengrui and He, Lehan and Zhou, Yijin and Shao, Jing and Zhuang, Bohan and Sheng, Lu},
  booktitle=cvpr,
  year={2026}
}

@inproceedings{lee2025perspective,
  title={Perspective-aware reasoning in vision-language models via mental imagery simulation},
  author={Lee, Phillip Y. and Je, Jihyeon and Park, Chanho and Uy, Mikaela Angelina and Guibas, Leonidas and Sung, Minhyuk},
  booktitle=iccv,
  year={2025}
}

@inproceedings{zhong2026eliciting,
  title={{Eliciting Complex Spatial Reasoning in MLLMs through Wide-Baseline Matching}},
  author={Zhong, Hao and Zhu, Muzhi and Zeng, Shenyan and Li, Anzhou and Chen, Cong and Geng, Hua and Shi, Duochao and Ye, Wentao and Lin, Tao and Chen, Hao and others},
  booktitle= cvpr,
  year={2026}
}

@inproceedings{xu2026multi,
  title={{Multi-SpatialMLLM: Multi-Frame Spatial Understanding with Multi-Modal Large Language Models}},
  author={Xu, Runsen and Wang, Weiyao and Tang, Hao and Chen, Xingyu and Wang, Xiaodong and Chu, Fu-Jen and Feiszli, Matt and Liang, Kevin J},
  booktitle=cvpr,
  year={2026}
}

@inproceedings{cai2026scaling,
  title={Scaling spatial intelligence with multimodal foundation models},
  author={Cai, Zhongang and Wang, Ruisi and Gu, Chenyang and Pu, Fanyi and Xu, Junxiang and Wang, Yubo and Yin, Wanqi and Yang, Zhitao and Wei, Chen and Zhou, Tongxi and others},
  booktitle=cvpr,
  year={2026}
}

@inproceedings{fan2026vlm,
  title={Vlm-3r: Vision-language models augmented with instruction-aligned 3d reconstruction},
  author={Fan, Zhiwen and Zhang, Jian and Li, Renjie and Zhang, Junge and Chen, Runjin and Hu, Hezhen and Wang, Kevin and Wang, Peihao and Qu, Huaizhi and Zhou, Shijie and others},
  booktitle=cvpr,
  year={2026}
}

@article{jang2026context,
  title={Context-Nav: Context-Driven Exploration and Viewpoint-Aware 3D Spatial Reasoning for Instance Navigation},
  author={Jang, Won Shik and Kim, Ue-Hwan},
  journal=cvpr,
  year={2026}
}

@inproceedings{yang2025thinking,
  title={Thinking in space: How multimodal large language models see, remember, and recall spaces},
  author={Yang, Jihan and Yang, Shusheng and Gupta, Anjali W and Han, Rilyn and Fei-Fei, Li and Xie, Saining},
  booktitle=cvpr,
  year={2025}
}

@inproceedings{zhang2025sphere,
  title={Sphere: Unveiling spatial blind spots in vision-language models through hierarchical evaluation},
  author={Zhang, Wenyu and Ng, Wei En and Ma, Lixin and Wang, Yuwen and Zhao, Junqi and Koenecke, Allison and Li, Boyang and Wang, Lu},
  booktitle=acl,
  year={2025}
}

@inproceedings{yeh2026seeing,
  title={{Seeing from Another Perspective: Evaluating Multi-View Understanding in MLLMs}},
  author={Yeh, Chun-Hsiao and Wang, Chenyu and Tong, Shengbang and Cheng, Ta-Ying and Wang, Ruoyu and Chu, Tianzhe and Zhai, Yuexiang and Chen, Yubei and Gao, Shenghua and Ma, Yi},
  booktitle=aaai,
  year={2026}
}
}


\end{document}